\pdfoutput=1
\documentclass{article}

\PassOptionsToPackage{numbers,compress,sort}{natbib}
\usepackage[preprint]{icwm}

\usepackage[utf8]{inputenc}
\usepackage[T1]{fontenc}
\usepackage{hyperref}
\usepackage{url}
\usepackage{booktabs}
\usepackage{amsfonts}
\usepackage{amsmath}
\usepackage{amssymb}
\usepackage{bm}
\usepackage{nicefrac}
\usepackage{microtype}
\usepackage{xcolor}
\usepackage{graphicx}
\usepackage{wrapfig}
\usepackage{multirow}
\usepackage{subcaption}
\usepackage{makecell}
\usepackage{tabularx}
\usepackage{float}
\usepackage{algorithm}
\usepackage{algpseudocode}
\makeatletter
\@ifundefined{proof}{}{}
\makeatother
\usepackage{amsthm}
\makeatletter
\@ifundefined{proposition}{}{}
\@ifundefined{corollary}{}{}
\makeatother
\newtheorem{proposition}{Proposition}
\newtheorem{corollary}{Corollary}
\usepackage[capitalize,noabbrev]{cleveref}
\hypersetup{colorlinks=true,linkcolor=black!70!blue,citecolor=black!70!blue,urlcolor=black!70!blue}
\newif\ifshowauthornotes\showauthornotesfalse

\definecolor{plancol}{HTML}{D9730D}
\definecolor{ctrlcol}{HTML}{2A73D9}
\definecolor{wamcol}{HTML}{7A4FB5}

\newcommand{\R}{\mathbb{R}}
\newcommand{\E}{\mathbb{E}}
\newcommand{\T}{\top}
\newcommand{\zbar}{\bar{Z}}
\newcommand{\norm}[1]{\lVert #1 \rVert}
\newcommand{\efree}{e_{\mathrm{free}}}
\newcommand{\ered}{e_{\mathrm{red}}}
\newcommand{\diag}{\operatorname{diag}}
\DeclareMathOperator*{\argmax}{arg\,max}
\DeclareMathOperator*{\argmin}{arg\,min}

\title{Decouple to Plan, Recouple to Control:\\ Long Horizon Goal Reaching using a World Model}

\author{%
  Ciem Cornelissen\thanks{Equal contribution (alphabetical order).} \quad
  David Vander Mijnsbrugge\footnotemark[1] \quad
  Pieter Simoens \\
  IDLab, Ghent University -- imec \\
  \texttt{\{ciem.cornelissen, david.vandermijnsbrugge\}@ugent.be}
}

\begin{document}

\maketitle
\setcounter{footnote}{0}

\begin{abstract}
World models can plan towards goals a few steps away, but a goal far away requires knowing where to go over the whole distance and how to act along the way. Existing methods answer both by training additional models. We show that two components suffice. A diffusion planner, trained on observations without actions, proposes several paths to the goal, and a frozen world model turns them into actions through standard model predictive control. Combining the two is not trivial: the planner does not know the dynamics, and the actions can move the learned state in only a few directions at a time. We address this with two signals computed while acting. How much the planner's paths disagree tells the controller which parts of a path to follow closely. The world model tells which part of the gap to the path the actions can close within their limits, which sets how far ahead to aim and which path the system is on. On four simulated tasks with goals a full demonstration away and a DROID 3D robotic manipulation benchmark in Isaac Lab, the method reaches the highest average success, recovers from mid-episode perturbations, gains further from a better world model, and runs faster than searching over actions.
\end{abstract}

\section{Introduction}
\label{sec:intro}

A world model, in the original sense of Schmidhuber ~\cite{schmidhuber1990online}, predicts how an environment responds to actions. A \emph{latent} world model encodes each observation into a latent state, and predicts how the environment transitions to a new latent state in response to an action. LeWM, for example, consists of an image encoder and an action-conditioned predictor trained on recorded trajectories of images and actions~\cite{lewm}. To reach a goal, a planner searches over action sequences~\cite{lewm,hansen2022tdmpc,hansen2024tdmpc2,zhou2024dinowm} with sampling-based methods like CEM~\cite{cem} or MPPI~\cite{mppi}.

Such search works for nearby goals but degrades as the goal lies further away. Longer action sequences enlarge the search space, and the candidate sequence that ends closest to the goal in latent space is not necessarily the one making the most progress~\cite{singh2026objective,vesessook2026hidden,misjudge}. A cost on the final state informs the search only when the goal lies within the planning horizon, which leads to short-sighted search.

Two things are needed to resolve this short-sighted search, without a task-specific policy. The system must know where to go over the full distance, and how to act to reach these states.
Current approaches obtain both by adding learning: restructured or retrained world models~\cite{deltajepa,agrjepa,djepa,rcaux}, world-action models~\cite{lewam,jointwam,dualwam,hilowam}, hierarchies~\cite{hwm,hilewm,hdflow}, subgoal models~\cite{sage,ffjepa} or learned inverse dynamics~\cite{xie2025ldp,leflow}. Each of these either lets one learned component answer both questions of where to go and how to act, or trains a second model to learn how to act, which the world model already knows.

We take a different position. A world model and a state generator are enough, provided they are combined correctly at test time. Where to go is a question about states, since the goal is itself a state, so it is answered by a state generator. How to act is a question about transitions, which the world model already predicts. As state generator we use a diffusion planner, trained on encoded observations without actions, which samples latent paths from the current state to the goal. The world model turns them into actions in closed loop: model predictive control uses its derivatives to adjust the actions so that the predicted states track the path as a reference, with no further training.

Decoupling both questions makes established model predictive control practices applicable, but recoupling raises a problem that classical tracking does not face.
Namely, the  reference to be tracked is a path in a latent space with hundreds of dimensions, in which the actions can move the state along only a few directions  at any moment. Also, the reference comes from a generator that does not know the dynamics. Most of the disagreement between plan and predicted states then lies in directions that are not constrained or no action can change.

We resolve this with two quantities, one from each component. The spread of the planner's samples is the controller's tracking metric, a minimal-intervention cost~\cite{todorov2002minimal} whose precision is regenerated with every plan for the current state and goal. The world model is used to split the disagreement between plan and prediction into a free part that no action can change and a reducible part that is limited by budget. The reducible part decides how far along a path to aim, so the speed follows from the dynamics, and the free part decides which sampled route the system is on.

Our contributions are: (i) A decoupling of goal reaching into an action-free planner and a world model, recoupled only through quantities computed at inference from a rollout and its derivatives, so that no inverse, action model or retraining is needed (\cref{sec:method}). (ii) The planner's sample spread is used as a tracking metric, which carries the planner's uncertainty into the controller (\cref{sec:metric}). (iii) The split of the plan's disagreement into a free and a reducible residual, which makes decisions work in a latent space that the actions cannot fully control (\cref{sec:reach,sec:switching}). (iv) Experiments on goals a whole demonstration episode away showing that (ii) and (iii) are each necessary, and that the control practice the decoupling makes available turns them into a closed-loop long-horizon planner, which also runs on 3D tabletop manipulation (\cref{sec:experiments}).

\section{Related work}
\label{sec:related}

\textbf{Latent space shaping} aims to improve the model so that the search becomes more reliable, by making predicted changes depend more strongly on the action, aligning latent distances with reachability, or predicting several steps at once~\cite{deltajepa,agrjepa,djepa,cui2026hamiltonian,vlwm,rcaux,epidm}. Embed to Control and its successors instead train the latent space to be locally linear so that iLQR applies~\cite{watter2015e2c}. These improvements are complementary to this work since we keep a general-purpose world model frozen and linearise it at inference. A better model directly translates to our controller. 

\textbf{Generative planners} such as diffusion and flow planners generate whole trajectories conditioned on the goal. Diffuser generates states and actions jointly~\cite{diffuser} while Decision Diffuser, Latent Diffusion Planning (LDP), and LeFlow generate state or latent trajectories and recover the actions with a learned inverse-dynamics model~\cite{ajay2023decisiondiffuser,xie2025ldp,leflow}. A recurring difficulty is that generated states do not necessarily correspond to feasible transitions~\cite{compdiffuser}, which motivates consistency losses~\cite{hjepa,hijp} and inverses conditioned on longer spans~\cite{gcidm,glamor}. 
LDP trains its planner without actions, and LeFlow uses a world model to check candidates, but not to compute the actions. Our path generator is closest to LDP's, but we differ in how this path is executed.

\textbf{Subgoal and hierarchical methods} predict reachable intermediate states or plan over macro-actions at coarser timescales~\cite{hwm,hilewm,dualwm,hjepa,hdflow}. Subgoal predictors choose intermediate states either at fixed increments, searching towards each in turn~\cite{sage,ffjepa}, or without fixing when they are reached~\cite{pertsch2020gcp,jayaraman2019tap}. Anchored Planning (AP) retrieves dataset segments as anchors for a world model~\cite{anchored}, building on replay-buffer graph search~\cite{eysenbach2019sorb}. These methods set how fast the plan is traversed through the subgoal spacing or the segment length, whereas our method derives the progress from the dynamics.

\textbf{Tracking control} optimises a window of actions through a model and executes the first, which is model predictive control. Iterating this optimisation is Gauss--Newton shooting as in iLQR and DDP~\cite{jacobson1970ddp,litodorov2004ilqr,tassa2012synthesis}, which is also used with learned latent dynamics~\cite{rybkin2021latco,watter2015e2c}. Following a geometric path with adaptive progress is path-following and contouring control~\cite{aguiar2008path,faulwasser2016path,lam2010mpcc,liniger2015racing}, and switching between candidate paths relates to multiple-model filtering~\cite{blom1988imm}. Deciding which directions to track by the inverse spread of reference trajectories is the minimal intervention principle of optimal feedback control~\cite{todorov2002minimal,todorov2002ofc}. In movement learning the precision of demonstrations weights an LQR tracker~\cite{calinon2016tutorial,paraschos2013promp}, with duration modeled separately~\cite{zeestraten2016variable}. 
When a reference cannot be reached, MPC for tracking replaces it by the closest admissible target~\cite{limon2008tracking,rawlings2008unreachable}, and as in~\cite{garone2017governors} we advance the reference only as far as the constraints allow. These methods assume that the actuators can move the tracked states~\cite{skogestad2005multivariable}. In a rank-deficient learned latent space this is often not the case, so we evaluate only the residual parts that the actions affect. Our model-error correction follows the disturbance models of offset-free MPC~\cite{pannocchia2003offset}.~\Cref{app:gibbs} further expands the control-as-inference view~\cite{kappen2005linear,levine2018inference,toussaint2009aico}.

\section{Method} \label{sec:method}\label{sec:inference}
We view goal reaching as inference over actions using a generative planner. This planner knows which states to go to, but not which actions produce them, and a world model knows how actions move the states, but not where to go.

\textbf{Setting.} A world model consists of an encoder $\phi$, which maps an observation $o$ to a latent state $z = \phi(o) \in \R^n$, and a predictor $f$, which maps a latent state and an action $u \in \R^m$ to the next latent state, $z_{t+1} = f(z_t, u_t)$. Given a goal latent $z_g$, either specified or encoded from an observation as $\phi(o_g)$, the task is to reach it within a budget of executed actions. The only requirement on the world model is that its predictions can be differentiated with respect to the actions, or queried for perturbed actions (\cref{app:jacobian}).

The planner provides a prior $q(\mu \mid z_0, z_g)$ over latent paths (\cref{sec:planner}). Around the prediction $\zbar$ of the current actions over a window of $\tau$ steps, the world model gives the change $M\delta U$ of the predicted latents caused by an action change $\delta U$ (\cref{sec:controller}). The controller computes
\begin{equation}
  p(\delta U \mid z_0, z_g) \;\propto\; q\big(\zbar + M\delta U \mid z_0, z_g\big)\; p(\delta U),
  \label{eq:posterior}
\end{equation}
where $p(\delta U)$ is a prior on the action change. The path prior provides paths as samples and the rest of this section computes \eqref{eq:posterior} from these. The spread of the samples sets the tracking weights (\cref{sec:metric}), the world model sets the aim point along a path (\cref{sec:reach}) and the choice of path among them (\cref{sec:switching}). The control loop corrects for model error and replans when progress stalls (\cref{sec:loop}). \cref{alg:loop} lists the full control loop, while \cref{app:gibbs,app:window,app:search} connect the posterior to action search and learned inverse dynamics.

\begin{wrapfigure}{r}{0.4\textwidth}
\centering
\includegraphics[width=\linewidth]{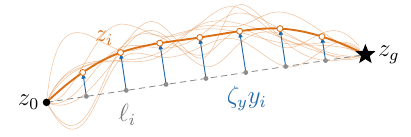}
\caption{\small A parametrized path as the straight line $\ell_i$ plus a deviation $\zeta_y y_i$ defining a bridge between $z_0$ and $z_g$.}
\label{fig:bridge}
\end{wrapfigure}

\subsection{The planner: A prior over latent paths}
\label{sec:planner}
The planner is a diffusion model that samples $K$ paths $\mu^{(k)} = (z^{(k)}_0, \dots, z^{(k)}_{P-1})$ from the current latent $z_0$ to the goal $z_g$. A path must start where the agent is and end exactly at the goal, so we parametrize the path as the straight line between the endpoints and a deviation that vanishes at both ends. This defines a global scale $\zeta_y$ (see~\cref{fig:bridge}), and we diffuse only the deviation $y$~\cite{srivastava2024planningusingschrodingerbridge,zhou2024ddbm}.
\begin{equation}
  z_i = \ell_i + \zeta_y y_i, \qquad \ell_i = z_0 + s_i (z_g - z_0),
  \label{eq:bridge}
\end{equation}
with $s_i = i/(P-1)$ and $y_0 = y_{P-1} = 0$. The endpoints are then exact throughout sampling, and the network spends its capacity on the shape of the path. The transformer conditioned on $z_0$ and $z_g$ predicts the clean deviation from a noised one, generating a bridge between the endpoints. Training mixes random segments of 16 to 128 points with whole encoded episodes, and at inference any number of waypoints can be queried. This results in paths that are ordered, but flexible in both shape and waypoint density. Architecture and training details are in \cref{app:planner}.

\subsection{The controller: A linear system from the world model}
\label{sec:controller}
Suppose a controller needs to track a reference path $\mu$ over the next $\tau$ steps. Starting from an action sequence $\bar U$, either from the previous MPC step or initialised, the predictor gives latents $\zbar$. Changing the actions by $\delta U$ changes these predictions, to first order, by $M\delta U$, where $M$ collects the derivatives, $F_t = \frac{\partial f}{\partial z}_{|z_t}$ and $B_t = \frac{\partial f }{\partial u}_{|u_t}$, of the predicted latents with respect to the actions.
\begin{equation}
  Z(\bar U + \delta U) \approx \zbar + M\, \delta U, \qquad
  M = \begin{bmatrix}
    B_0 & 0 & \cdots & 0 \\
    F_1 B_0 & B_1 & \cdots & 0 \\
    \vdots & & \ddots & \vdots \\
    F_{\tau-1} \cdots F_1 B_0 & \cdots & & B_{\tau-1}
  \end{bmatrix} \in \R^{\tau n \times \tau m},
  \label{eq:ltv}
\end{equation}

\begin{wrapfigure}[12]{r}{0.4\textwidth}
\centering
\includegraphics[width=\linewidth]{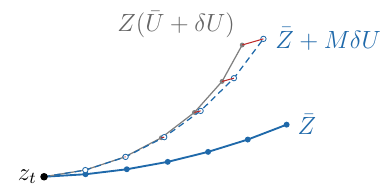}
\caption{\small From $z_t$, $\bar U$ predicts $\bar Z$; for $\delta U$, the linearisation $\bar Z + M\delta U$ of \eqref{eq:ltv} estimates $Z(\bar U + \delta U)$.}
\label{fig:linearise}
\end{wrapfigure}

The controller chooses the action change that brings the predictions closest to the reference by minimizing the following cost.
\begin{equation}
  J(\delta U) = \tfrac12 \norm{\zbar + M\delta U - \mu}_Q^2 + \tfrac12\,  \norm{\delta U}_R^2
  \label{eq:track}
\end{equation}
This cost \eqref{eq:track} is the negative logarithm of \eqref{eq:posterior} under a Gaussian approximation of the path prior around the followed path, $q(Z \mid z_0, z_g) \approx \mathcal N(\mu, Q^{-1})$, and a Gaussian action prior $p(\delta U) = \mathcal N(0, R^{-1})$. Because the control step uses the world model's own predictions and derivatives, no second model has to be learned or kept consistent with the first. This linearisation is only locally accurate, so we perform $N$ iterations per control step, re-predicting after each and bounding each by $\norm{\delta U} \le b/N$, where $b$ is the action budget of one control step. The action prior penalty $R$ is then $\ell I$, with $\ell \ge 0$ the multiplier that enforces the bound, so the action prior is what keeps each step close to where the linearisation holds. The step change has a closed form up to this scalar (see \cref{app:solver}).

\subsection{How to track the generated plans}
\label{sec:metric}

\begin{wrapfigure}{r}{0.4\textwidth}
\centering
\includegraphics[width=\linewidth]{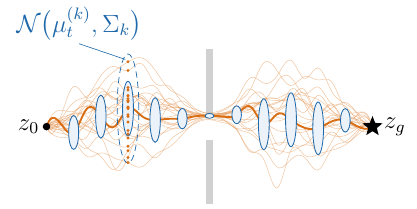}
\caption{\small Sampled paths from $z_0$ to $z_g$ pass through a gap. The deviations of the other $K-1$ samples from the followed path $\mu^{(k)}$ define the Gaussian approximation $\mathcal N(\mu^{(k)}_t, \Sigma_{k, t})$ of \eqref{eq:spiked}. The ellipses show its $1\sigma$ extent at each waypoint, here in the diagonal case \eqref{eq:precision}.
}
\label{fig:spread}
\end{wrapfigure}
The tracking cost matrix, $Q \in \mathbb{R}^{\tau n \times \tau n}$, decides how closely each coordinate of the path is followed. We take it from the planner's samples, aligned by arc length so that corresponding points are compared. The natural choice for the followed path $k$ is the inverse of its planning covariance, $Q_k = \Sigma_k^{-1}$, estimated from the deviations of the other samples, $[\mu^{(j)} - \mu^{(k)}]_{j \neq k}$. The full covariance is impractical to invert, scaling as $O((\tau n)^3)$. The form that is easiest to invert is a diagonal matrix $D_k = \operatorname{diag}(V_k)$ with a floor $\sigma_0^2$ that bounds the precision of coordinates on which the samples agree.
\begin{equation}
  V_{k,t,i} = \max\Big( \tfrac{1}{K-1} \textstyle\sum_{j \neq k} \big(\mu^{(j)}_{t,i} - \mu^{(k)}_{t,i}\big)^2,\; \sigma_0^2 \Big)
  \label{eq:precision}
\end{equation}
We treat the waypoints of the window independently, so $Q_k$ is block-diagonal over time. When the samples also vary together across latent coordinates at a waypoint, we keep the $r$ dominant correlated modes alongside the residual diagonal $D_{k,t}$ (subtracting the retained low-rank diagonal before flooring at $\sigma_0^2$; \cref{app:planset}). Here $U_{k, t} \in \mathbb{R}^{n \times r}$ are the leading singular vectors of the deviations and $\Lambda_{k, t}$ their variances.
\begin{equation}
  \Sigma_{k,t} \approx D_{k,t} + U_{k,t} \Lambda_{k,t} U_{k,t}^\top, \qquad
  Q_{k,t} = D_{k,t}^{-1} - D_{k,t}^{-1} U_{k,t} \big(\Lambda_{k,t}^{-1} + U_{k,t}^\top D_{k,t}^{-1} U_{k,t}\big)^{-1} U_{k,t}^\top D_{k,t}^{-1},
  \label{eq:spiked}
\end{equation}
which the Woodbury identity inverts with only an $r \times r$ solve and $r = 0$ recovers the diagonal.

The reference is the path $\mu^{(k)}$ itself, so deviations in directions on which the sampled paths do not agree are not corrected, which is the minimal intervention principle~\cite{todorov2002minimal}. Unlike a precision fitted to demonstrations~\cite{calinon2016tutorial}, this one is conditioned on the current state and goal and regenerated with every plan. 
The same metric is used in \cref{sec:reach}, while route selection (\cref{sec:switching}) can use either this metric or an isotropic floor (\cref{tab:controller-settings}). Using the planner's spread directly couples the planner's generative prior to the control.

\subsection{How to move along the plan}
\label{sec:reach}

The planner now says where to go with a reference and how tightly to track it, but not how far along it the controller should aim within the next $\tau$ steps. Aiming too close wastes time and aiming too far asks for changes the actions cannot produce. This is the subgoal problem from~\cref{sec:intro}. We inform the controller with the stretch of the plan it should track by asking what the actions could reach under the budget $b$.

\textbf{What the actions can reach} is measured by the deviation of the window in the plan's tracking metric, $d = Q_k^{1/2}(\mu^{(k)} - \zbar)$, and the action change $w = \delta U$, bounded by the budget of the whole control step, $\lVert w\rVert \le b$, rather than the per-iteration bound $b/N$ of~\cref{sec:controller}.
The linearisation gives $d = Aw$ with
\begin{equation}
  A = Q_k^{1/2} M = \Phi S \Psi^\T = \textstyle\sum_i \sigma_i \phi_i \psi_i^\T .
  \label{eq:svd}
\end{equation}
\begin{wrapfigure}{r}{0.5\textwidth}
\centering
\includegraphics[width=\linewidth]{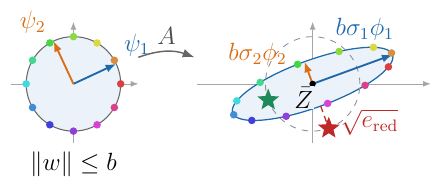}
\caption{\small Action changes within the budget $\norm{w} \le b$ are mapped by $A = \Phi S\Psi^\T$ onto an ellipsoid of predicted changes with semi-axes $b\sigma_i\phi_i$. The red line represents the reducible residual of a state.}
\label{fig:budget}
\end{wrapfigure}
Each right singular vector $\psi_i$ is a pattern of actions over the window, $\phi_i$ the change of the predicted latents it causes, and $\sigma_i$ its strength relative to the spread of the plan. Under the budget the reachable changes form an ellipsoid with semi-axes $b\sigma_i\phi_i$, see \cref{fig:budget}. We use this as a function of the normalised arc length $a \in [0,1]$ along the plan: the stretch $\mu^{(k)}(a)$ that ends at $a$, its deviation from the prediction, $d(a) = Q_k^{1/2}(\mu^{(k)}(a) - \zbar)$, and projected action coordinates $\xi = \Phi^\T d$. The distance between the deviation and what the actions can reach then splits as
\begin{equation}
  \efree(a) = \min_w \norm{Aw{-}d}^2 = \norm{d}^2{-}\norm{\xi}^2, \quad
  e(a) = \min_{\norm{w}\le b} \norm{Aw{-}d}^2 = \efree(a) + \ered(a).
  \label{eq:residuals}
\end{equation}
The \emph{free} part $\efree$ is the mismatch that no change of the actions can remove under the current linearisation. The \emph{reducible} part $\ered = \sum_i \lambda^2 \xi_i^2 / (\sigma_i^2 + \lambda)^2$ is what more action could remove but the budget does not allow. Here, $\lambda$ is the multiplier of the trust-region problem~\cite{more1983trust}, the root of a scalar equation (\cref{app:route}).

\begin{wrapfigure}{r}{0.5\textwidth}
\includegraphics[width=\linewidth]{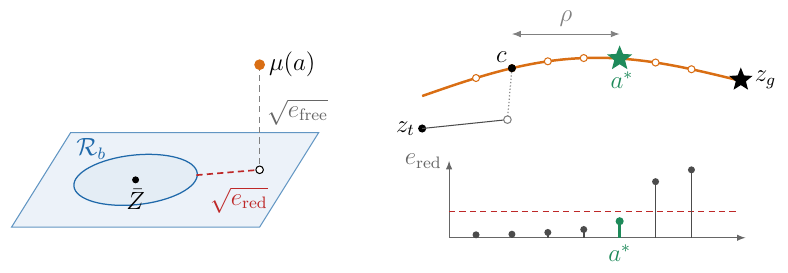}
\caption{\small The controller aims at the furthest candidate $a^*$ whose reducible residual passes the tolerance, searching up to the goal or at least $\rho$ beyond the coast point $c$ where unchanged actions lead (\cref{app:frontier}).}\label{fig:reach}
\end{wrapfigure}
\textbf{This split is a necessity}, since unlike in classical tracking (\cref{sec:intro}), the free part is not small in latent space. The window has $\tau n$ latent coordinates but only $\tau m$ action dimensions, $\operatorname{rank} A \le \tau m \ll \tau n$, and the path comes from a generator that does not produce paths consistent with the dynamics. Most of the mismatch is therefore free, meaning in a direction that is not actionable, and this increases with the length of the stretch. Choosing the stretch by the total residual therefore results in a controller that stalls, because it always prefers the shortest stretch.

Instead, the stretch is computed from the reducible residual by ranking candidates $a_m$ spaced in arc length along the remaining path, up to the goal or beyond it if the budgeted actions could push the window's end further (\cref{app:frontier}). The controller aims at the furthest candidate whose reducible part is within a tolerance of the smallest, the $\chi^2$ quantile of $p_\chi = 0.99$ (\cref{app:tolerances}), with staying in place always a candidate (\cref{fig:reach}).
\begin{equation}
  a^* = \max \big\{ a_m : \ered(a_m) \le \min_{a'} \ered(a') + \chi^2_{\operatorname{rank} A}(p_\chi) \big\},
  \label{eq:frontier}
\end{equation}
The rule asks whether a stretch is too far to reach in time, not whether the path is feasible. It plays the role of a reference governor~\cite{garone2017governors}, with the unreachable part of the reference removed before the test. This results in the progress along the path following from the dynamics and the budget $b$ rather than from any fixed timing.

\subsection{Which plan to follow}
\label{sec:switching}
\begin{wrapfigure}[10]{r}{0.4\textwidth}
\centering
\includegraphics[width=\linewidth]{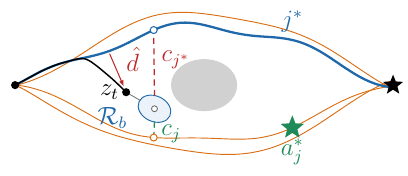}
\caption{\small Model error $\hat d$ disturbs the system off the followed path $j^*$. Among the paths, within a tolerance, the one that reaches furthest within the budget is chosen.}
\label{fig:routes}
\end{wrapfigure}

The diffusion planner generates not one plan, but $K$ plans sampled from a multi-modal distribution. Wherever the data contains several ways to reach the goal, the generated routes differ (\cref{fig:routes}). Averaging them would destroy these choices, so the controller follows one path, as before, and keeps the others as alternatives.

The residuals defined previously allow us to make this choice. Whether the system is still on path $j$ is a question about the free part. The stretch whose points all lie at the current progress $a_j$ on path $j$ has a free residual $c_j$, the mismatch between the predicted window and path $j$ that no action removes. How far the system can get along another path $j$ is its reach $a^*_j$ from \eqref{eq:frontier}. Among the consistent paths the controller follows the one that reaches furthest via the following selection:
\begin{equation}
  j^* = \argmax_j \big\{ a^*_j : c_j \le \min_k c_k + \kappa_c \big\}
  \label{eq:select}
\end{equation}
The tolerance $\kappa_c$ is the noise level by which the free residuals of two consistent paths differ, and a hysteresis on the reach keeps the current path when another is only marginally better, so near-equal paths do not alternate. In practice the paths are compared by total cost on a shared progress grid, a cheaper approximation (\cref{app:implementation}). The relation to a posterior over paths and actions is in \cref{app:route}.

\subsection{Closing the loop}
\label{sec:loop}
After the optimised actions are executed, comparing the observation with the prediction closes the loop and gives both a replanning signal and a model-error correction. All loop settings are listed in \cref{app:hyper}.

\noindent
\textbf{Replanning.} While the system advances, its progress along the followed path and the chosen end point $a^*$ both increase. The controller samples $K$ new paths from the current latent whenever progress stalls or the one-step prediction residual exceeds a surprise threshold $\gamma_r$ (\cref{app:hyper}). Stalling may reflect unsuitable paths, model error or a controller failure, while the surprise trigger catches sudden disturbances immediately. Unlike switching, which chooses among the paths, replanning asks for new ones. 

\textbf{Model error.} The world model does not know about disturbances which appear as model error, so its predictions keep returning to the path the system is leaving. We track the one-step prediction error $\hat d = \mathrm{EMA}\big(z_t - f(z_{t-1}, u_{t-1})\big)$ and shift the predictions used in route selection to $\bar z_s + s\hat d$ at step $s$.\footnote{This assumes a constant drift and is a heuristic.}

\section{Experiments}
\label{sec:experiments}

The experiments ask whether the method reaches far goals (\cref{sec:exp-main}), what each component contributes, the path prior (\cref{sec:exp-planner}), the tracking metric from the sample spread (\cref{sec:exp-precision}), and the control practice they make usable (\cref{sec:exp-loop}), and how the approach scales to 3D robotic manipulation (\cref{sec:exp-droid}).

\textbf{Setup.} We evaluate on four standard world-model environments: TwoRoom, DMControl Reacher~\cite{tassa2018dmcontrol}, PushT, and OGBench Cube~\cite{park2025ogbench}. Following LeWM's evaluation~\cite{lewm}, start and goal come from expert test episodes, the goal being the state $H$ environment steps after the start. The maximum testable offset is $H = 100$ on TwoRoom and $H = 200$ on Reacher, PushT and Cube. Every method gets the same episodes and a budget of $2H$ environment steps. As world model we use $\Sigma$-LeWM~\cite{zu2026sigma}, a LeWM variant whose predictions respond more strongly to the actions. On Reacher, PushT and Cube we use the public $\Sigma$-LeWM checkpoints, whose training data overlaps the evaluation episodes. The path priors and all same-latent baselines exclude them, so comparisons within $\Sigma$-LeWM share the same model, and on TwoRoom, where the checkpoint excludes them, the results follow the same pattern (\cref{app:env-protocol}). Since the controller is not tied to one world model, \cref{tab:wm-swap} also runs it on the original LeWM, where it stays below the success with $\Sigma$-LeWM, motivating our choice of world model. Comparisons with baselines (\cref{tab:main-results,tab:controller-comparison,tab:wm-swap}) and the closed-loop ablations (\cref{tab:control-practice}) report the mean and standard deviation of the success rate over the held-out seeds 62, 72, and 82, with 50 episodes each. The per-environment settings were chosen on the development seeds 32, 42, and 52, on which the studies of \cref{tab:where-to-go,tab:rank-isotropic} are also run (\cref{app:hyper}). 

\subsection{Long-horizon goal reaching}
\label{sec:exp-main}

Table~\ref{tab:main-results} compares our method with three different types of baseline methods: latent world-model planners that search over actions or are guided by action proposals or subgoals, and offline goal-conditioned policies. Each approach struggles in its own way. Direct action search struggles at these horizons across all environments. Proposals and subgoals saturate navigation and reaching but do not perform well on the two manipulation tasks. The offline policies solve one manipulation task, Cube, but not the other. The strongest tested method, HIQL, still struggles on contact-rich PushT. Our method is the only one that performs well in all four environments, leading both manipulation tasks and reaching the highest mean success. 
\begin{table}[tbp]
\centering
\caption{Long-horizon goal-reaching success (\%) at the maximum tested offset in four environments, and the mean over environments. Mean $\pm$ std over 3 held-out seeds $\times$ 50 episodes; best per column in bold. $^\dagger$Best schedule (15-frame) evaluated beyond its trained offset (\cref{app:closest}).}
\label{tab:main-results}
\scriptsize
\renewcommand{\arraystretch}{0.95}
\setlength{\tabcolsep}{4pt}
\begin{tabular}{llrrrrr}
\toprule
 & Method & TwoRoom & Reacher & PushT & Cube & Mean \\
\midrule
\multirow{4}{*}{\shortstack[l]{\textit{WM}\\\textit{search}}}
 & LeWM CEM & 14.0 {\scriptsize$\pm$3.5} & 57.3 {\scriptsize$\pm$5.0} & 6.0 {\scriptsize$\pm$6.9} & 2.7 {\scriptsize$\pm$1.2} & 20.0 {\scriptsize$\pm$3.5} \\
 & $\Sigma$-LeWM CEM & 30.0 {\scriptsize$\pm$3.5} & 60.7 {\scriptsize$\pm$6.1} & 4.0 {\scriptsize$\pm$3.5} & 4.7 {\scriptsize$\pm$3.1} & 24.8 {\scriptsize$\pm$2.3} \\
 & $\Sigma$-IDWM ($\alpha=0$) & 53.3 {\scriptsize$\pm$5.0} & 38.0 {\scriptsize$\pm$10.6} & 22.0 {\scriptsize$\pm$3.5} & 6.0 {\scriptsize$\pm$3.5} & 29.8 {\scriptsize$\pm$2.8} \\
 & H-JEPA & 59.3 {\scriptsize$\pm$1.2} & 38.0 {\scriptsize$\pm$6.0} & 24.0 {\scriptsize$\pm$5.3} & 2.7 {\scriptsize$\pm$2.3} & 31.0 {\scriptsize$\pm$0.5} \\
\midrule
\multirow{3}{*}{\shortstack[l]{\textit{Proposal/}\\\textit{subgoal}}}
 & AP-CEM & \textbf{100.0} {\scriptsize$\pm$0.0} & \textbf{100.0} {\scriptsize$\pm$0.0} & 69.3 {\scriptsize$\pm$4.2} & 12.0 {\scriptsize$\pm$5.3} & 70.3 {\scriptsize$\pm$2.4} \\
 & SAGE$^\dagger$ & 98.7 {\scriptsize$\pm$2.3} & \textbf{100.0} {\scriptsize$\pm$0.0} & 45.3 {\scriptsize$\pm$1.2} & 3.3 {\scriptsize$\pm$2.3} & 61.8 {\scriptsize$\pm$0.8} \\
 & AP-rank & \textbf{100.0} {\scriptsize$\pm$0.0} & \textbf{100.0} {\scriptsize$\pm$0.0} & 68.7 {\scriptsize$\pm$9.9} & 22.0 {\scriptsize$\pm$2.0} & 72.7 {\scriptsize$\pm$2.5} \\
\midrule
\multirow{2}{*}{\shortstack[l]{\textit{Offline}\\\textit{policy}}}
 & GCBC (Diff.\ Policy)~\cite{diffusionpolicy} & 82.0 {\scriptsize$\pm$3.5} & 50.0 {\scriptsize$\pm$6.9} & 12.0 {\scriptsize$\pm$5.3} & 81.3 {\scriptsize$\pm$4.6} & 56.3 {\scriptsize$\pm$2.3} \\
 & HIQL~\cite{hiql} & \textbf{100.0} {\scriptsize$\pm$0.0} & 88.7 {\scriptsize$\pm$4.2} & 47.3 {\scriptsize$\pm$13.0} & 75.3 {\scriptsize$\pm$3.1} & 77.8 {\scriptsize$\pm$2.3} \\
\midrule
 & Ours & 96.0 {\scriptsize$\pm$5.3} & 93.3 {\scriptsize$\pm$3.1} & \textbf{74.0} {\scriptsize$\pm$8.0} & \textbf{91.3} {\scriptsize$\pm$4.2} & \textbf{88.7} {\scriptsize$\pm$2.9} \\
\bottomrule
\end{tabular}
\end{table}
\begin{table}[tbp]
\centering
\caption{Long-horizon goal-reaching success (\%) across the four environments when acting in the same frozen $\Sigma$-LeWM latent space, held-out seeds. P-D is a direct goal-conditioned policy mapping $(z_t, z_g) \to u_t$ with no path planner. IDM-1 and IDM-w follow the same bridge diffusion paths with learned one-step and windowed inverse heads, while Frontier CEM searches towards the same reach-frontier waypoints of \eqref{eq:frontier}. Like the baselines, Ours (stall only) replans only when progress stalls.}
\label{tab:controller-comparison}
\scriptsize
\renewcommand{\arraystretch}{0.95}
\setlength{\tabcolsep}{4pt}
\begin{tabular}{llrrrrr}
\toprule
 & Method & TwoRoom & Reacher & PushT & Cube & Mean \\
\midrule
\textit{No paths}
 & P-D & \textbf{100.0} {\scriptsize$\pm$0.0} & 90.7 {\scriptsize$\pm$2.3} & 19.3 {\scriptsize$\pm$3.1} & \textbf{98.7} {\scriptsize$\pm$2.3} & 77.2 {\scriptsize$\pm$1.3} \\
\midrule
\multirow{5}{*}{\shortstack[l]{\textit{Same}\\\textit{paths}}}
 & IDM-w & 70.0 {\scriptsize$\pm$9.2} & 26.0 {\scriptsize$\pm$2.0} & 8.7 {\scriptsize$\pm$5.8} & 68.0 {\scriptsize$\pm$6.0} & 43.2 {\scriptsize$\pm$3.1} \\
 & IDM-1 & 95.3 {\scriptsize$\pm$3.1} & 80.0 {\scriptsize$\pm$0.0} & 42.0 {\scriptsize$\pm$9.2} & \textbf{98.7} {\scriptsize$\pm$2.3} & 79.0 {\scriptsize$\pm$2.6} \\
 & Frontier CEM & 90.0 {\scriptsize$\pm$7.2} & 90.0 {\scriptsize$\pm$2.0} & \textbf{74.0} {\scriptsize$\pm$8.0} & 56.0 {\scriptsize$\pm$6.0} & 77.5 {\scriptsize$\pm$4.8} \\
 & Ours (stall only) & 94.7 {\scriptsize$\pm$4.2} & 90.0 {\scriptsize$\pm$2.0} & \textbf{74.0} {\scriptsize$\pm$8.7} & 89.3 {\scriptsize$\pm$1.2} & 87.0 {\scriptsize$\pm$2.6} \\
 & Ours & 96.0 {\scriptsize$\pm$5.3} & \textbf{93.3} {\scriptsize$\pm$3.1} & \textbf{74.0} {\scriptsize$\pm$8.0} & 91.3 {\scriptsize$\pm$4.2} & \textbf{88.7} {\scriptsize$\pm$2.9} \\
\bottomrule
\end{tabular}
\end{table}

Table~\ref{tab:controller-comparison} further isolates the role of the controller within the same frozen $\Sigma$-LeWM latent space by comparing our training-free tracker against three learned action heads: a direct goal-conditioned policy with no path planner (P-D), and two inverse-dynamics controllers that execute the same planner paths through a learned one-step (IDM-1) or windowed (IDM-w) inverse model. P-D and IDM-1 are strong on navigation, reaching and Cube, whereas the windowed inverse (IDM-w) degrades throughout, and all three learned heads fall short on contact-rich PushT. This is likely because one regression towards a latent several steps ahead loses precision when contact dynamics or latent-space curvature are encountered (\cref{app:window}). Aiming CEM at the same reach-frontier waypoints recovers most of the gap over goal-directed search (\cref{app:rate-matched}), yet still lags on Cube and runs more than twice as slowly because Gauss--Newton reuses the window Jacobian $M$. Tracking the same paths through the frozen world model gives the highest mean overall without training an additional policy or inverse model.

The gap widens further under mid-episode object kicks (\cref{app:perturbations}): augmenting only the action-free path prior with post-kick trajectories (leaving the world model and controller unchanged), our method recovers 75.3\% on Cube and 63.3\% on PushT, whereas IDM-1 following the exact same recovery paths reaches only 40.0\% and 25.3\% even with our surprise trigger and route switching. Even with the frozen demonstration prior, our controller still outperforms IDM-1 on both tasks (\cref{tab:mid-kick}).

\subsection{The path prior tells us where to go}
\label{sec:exp-planner}
In this experiment the controller is fixed and only the paths it follows change, which measures the contribution of the generative planner and its reference $\mu$. Table~\ref{tab:where-to-go} tracks the straight line as a minimal baseline and the expert latents of the evaluation episode as an oracle, and compares them with the bridge diffusion planner at $K \in \{1, 5, 25\}$ samples. With $K=1$ the controller follows a single sampled path, without a spread or alternative routes.

\begin{table}[tbp]
\centering
\caption{Success (\%) across environments when varying only the latent path prior with a fixed controller, development seeds. The privileged expert path tracks ground-truth evaluation trajectories with constant precision $Q = \sigma_0^{-2} I$. For the planner, increasing the draw count $K$ also influences the precision metric $Q$ and the set of alternative routes available for switching.}
\label{tab:where-to-go}
\scriptsize
\renewcommand{\arraystretch}{0.95}
\setlength{\tabcolsep}{4pt}
\begin{tabular}{lrrrr}
\toprule
Method & TwoRoom  & Reacher  & PushT  & Cube  \\
\midrule
Straight line & 0.7{\scriptsize$\pm$1.2} & 9.3{\scriptsize$\pm$4.2} & 1.3{\scriptsize$\pm$2.3} & 0.0{\scriptsize$\pm$0.0} \\
\midrule
Bridge $K{=}1$ & 80.7{\scriptsize$\pm$5.8} & 72.0{\scriptsize$\pm$11.1} & 67.3{\scriptsize$\pm$3.1} & 46.0{\scriptsize$\pm$17.3} \\
Bridge $K{=}5$ & 93.3{\scriptsize$\pm$1.2} & 87.3{\scriptsize$\pm$4.6} & 68.7{\scriptsize$\pm$5.0} & 71.3{\scriptsize$\pm$11.4} \\
Bridge $K{=}25$ (ours) & \textbf{98.0}{\scriptsize$\pm$2.0} & \textbf{91.3}{\scriptsize$\pm$1.2} & \textbf{75.3}{\scriptsize$\pm$1.2} & \textbf{91.3}{\scriptsize$\pm$3.1} \\
\midrule
Expert path & 77.3{\scriptsize$\pm$3.1} & 60.0{\scriptsize$\pm$7.2} & 74.7{\scriptsize$\pm$2.3} & 88.7{\scriptsize$\pm$3.1} \\
\bottomrule
\end{tabular}
\end{table}
\noindent
Without a learned prior, tracking the straight line between start and goal in latent space fails completely across every environment. This indicates that Euclidean distance in this space is a poor measure of progress, as discussed further in \cref{app:distance}. A single bridge diffusion path, $K=1$, already makes the method a strong long-horizon planner, and increasing the number of samples improves performance monotonically in every environment. With $K=25$ the learned prior also matches or exceeds tracking the privileged expert trajectory in every environment, clearly on TwoRoom and Reacher. We attribute this to a single privileged trajectory having neither an uncertainty-weighted precision nor alternative routes when dynamics errors accumulate. The ensemble spread and route diversity of the diffusion prior seem to be positively contributing to closed-loop tracking.

\subsection{The planner's spread as tracking metric}
\label{sec:exp-precision}
The tracking cost $Q$ is where the uncertainty of the planner enters the controller, as a diagonal-plus-low-rank approximation of the covariance of the plan samples. \Cref{tab:rank-isotropic} compares tracking at different ranks and with isotropic weights, which track each latent coordinate of the path equally firmly, including those in which the sampled paths disagree and which therefore carry no information about where to go.
\begin{table}[tbp]
\centering
\caption{Precision of the tracking cost. Success (\%) with isotropic and sample-spread weights at covariance rank $r$, $K = 25$. Mean $\pm$ std over 3 development seeds $\times$ 50 episodes; best per column in bold.}
\label{tab:rank-isotropic}
\scriptsize
\renewcommand{\arraystretch}{0.95}
\setlength{\tabcolsep}{4pt}
\begin{tabular}{llrrrr}
\toprule
 & & TwoRoom & Reacher & PushT & Cube \\
\midrule
\textit{Isotropic} & $\sigma_0^{-2} I$ & 70.7 {\scriptsize$\pm$4.2} & 85.3 {\scriptsize$\pm$5.0} & 70.7 {\scriptsize$\pm$3.1} & 66.0 {\scriptsize$\pm$3.5} \\
\midrule
\multirow{5}{*}{\shortstack[l]{\textit{Sample}\\\textit{spread}}}
 & $r=0$ (diagonal) & \textbf{98.0} {\scriptsize$\pm$2.0} & \textbf{91.3} {\scriptsize$\pm$1.2} & 69.3 {\scriptsize$\pm$3.1} & 68.7 {\scriptsize$\pm$4.6} \\
 & $r=2$ & 74.0 {\scriptsize$\pm$0.0} & 84.0 {\scriptsize$\pm$2.0} & 66.0 {\scriptsize$\pm$6.0} & 78.0 {\scriptsize$\pm$2.0} \\
 & $r=4$ & 56.7 {\scriptsize$\pm$3.1} & 82.7 {\scriptsize$\pm$4.2} & 66.0 {\scriptsize$\pm$0.0} & 80.7 {\scriptsize$\pm$11.0} \\
 & $r=8$ & 49.3 {\scriptsize$\pm$4.2} & 74.7 {\scriptsize$\pm$1.2} & \textbf{75.3} {\scriptsize$\pm$1.2} & 87.3 {\scriptsize$\pm$8.1} \\
 & $r=16$ & 50.7 {\scriptsize$\pm$3.1} & 72.0 {\scriptsize$\pm$2.0} & 70.7 {\scriptsize$\pm$2.3} & \textbf{91.3} {\scriptsize$\pm$3.1} \\
\bottomrule
\end{tabular}
\end{table}

With isotropic weights, mean success falls to a similar overall level as tracking the expert path from~\cref{tab:where-to-go}, which also has no spread to use. With the best rank, the spread outperforms isotropic weights in every environment. On navigation and reaching, the diagonal precision is best and additional modes estimated from $K=25$ samples mostly add noise. On the contact-rich manipulation tasks, retaining correlated modes helps, most clearly on Cube, where success rises steadily with the rank. Because the same metric scales the reach and consistency tests, the floor $\sigma_0^2$ also sets a global gain on how far the controller aims and which path it follows, compounding the influence of $Q$.

\subsection{The controller tells us how to act}
\label{sec:exp-loop}
\Cref{tab:control-practice} removes one mechanism of the closed loop at a time, with the paths and the tracking metric fixed (using the stall-only baseline to isolate the nominal mechanisms independently of the perturbation trigger in \cref{app:perturbations}). Choosing the stretch by its reducible residual matters most. A fixed pace along the path falls behind in every environment except Cube, even when tuned per environment (\cref{app:heldout-ablations}). Testing the total instead of the reducible residual fails as well, because most of the residual is free and grows with the length of the stretch, so the controller keeps choosing stretches that are too short. Switching and replanning turn the budget into completions: each helps on its own, replanning more than switching, and removing both costs the most on average. Correcting the model error has a smaller, task-dependent effect, largest on contact-rich PushT.

\begin{table}[tbp]
\centering
\caption{Closed-loop ablations relative to the matched stall-only baseline. ``Tuned fixed pace'' uses per-environment paces chosen on development data (\cref{app:heldout-ablations}).}
\label{tab:control-practice}
\scriptsize
\renewcommand{\arraystretch}{0.95}
\setlength{\tabcolsep}{3.5pt}
\begin{tabular}{lrrrrr}
\toprule
 & TwoRoom & Reacher & PushT & Cube & Mean \\
\midrule
Ours (stall only) & 94.7{\scriptsize$\pm$4.2} & 90.0{\scriptsize$\pm$2.0} & \textbf{74.0}{\scriptsize$\pm$8.7} & 89.3{\scriptsize$\pm$1.2} & \textbf{87.0}{\scriptsize$\pm$2.6} \\
\midrule
Fixed pace & 8.7{\scriptsize$\pm$6.1} & 15.3{\scriptsize$\pm$4.2} & 1.3{\scriptsize$\pm$1.2} & \textbf{92.7}{\scriptsize$\pm$3.1} & 29.5{\scriptsize$\pm$1.0\,($-$57.5)} \\
Tuned fixed pace & 58.0{\scriptsize$\pm$8.0} & 64.7{\scriptsize$\pm$11.0} & 57.3{\scriptsize$\pm$6.4} & \textbf{92.7}{\scriptsize$\pm$3.1} & 68.2{\scriptsize$\pm$4.5\,($-$18.8)} \\
Total residual & 56.7{\scriptsize$\pm$6.4} & 76.7{\scriptsize$\pm$7.6} & 25.3{\scriptsize$\pm$6.1} & 18.7{\scriptsize$\pm$4.2} & 44.3{\scriptsize$\pm$2.3\,($-$42.7)} \\
\midrule
No switching & 94.7{\scriptsize$\pm$1.2} & 78.0{\scriptsize$\pm$6.0} & 70.0{\scriptsize$\pm$7.2} & 85.3{\scriptsize$\pm$2.3} & 82.0{\scriptsize$\pm$3.3\,($-$5.0)} \\
No replanning & 86.7{\scriptsize$\pm$5.0} & 63.3{\scriptsize$\pm$3.1} & 64.7{\scriptsize$\pm$1.2} & 84.7{\scriptsize$\pm$9.2} & 74.8{\scriptsize$\pm$4.2\,($-$12.2)} \\
Neither & 88.7{\scriptsize$\pm$4.2} & 38.0{\scriptsize$\pm$4.0} & 64.0{\scriptsize$\pm$5.3} & 63.3{\scriptsize$\pm$8.1} & 63.5{\scriptsize$\pm$1.0\,($-$23.5)} \\
\midrule
No model-error correction & \textbf{96.7}{\scriptsize$\pm$3.1} & \textbf{90.7}{\scriptsize$\pm$6.1} & 68.7{\scriptsize$\pm$4.2} & 90.7{\scriptsize$\pm$4.2} & 86.7{\scriptsize$\pm$1.3\,($-$0.3)} \\
\bottomrule
\end{tabular}
\end{table}

\subsection{Scaling to 3D robotic manipulation (DROID)}
\label{sec:exp-droid}

To test scaling to 3D manipulation, we evaluate on five Isaac Lab~\cite{mittal2023orbit} tabletop tasks adapted from DROID~\cite{droid}: cube to bowl, SPAM or marker to bin with distractors, banana to bin, and a two-stage cube-then-banana sequence (\cref{app:droid}).

\begin{table}[tbp]
\centering
\caption{Success on five DROID tabletop manipulation tasks in Isaac Lab (12 held-out layouts each, 60 total). Our controller uses the same adapted LeWM that scores 0/60 under direct search.}
\label{tab:droid}
\scriptsize
\renewcommand{\arraystretch}{0.95}
\setlength{\tabcolsep}{4pt}
\begin{tabular}{@{}lcccccr@{}}
\toprule
Method & Cube to bowl & SPAM to bin & Marker to bin & Banana to bin & Cube then banana & Total \\
\midrule
LeWM (adapted) & 0/12 & 0/12 & 0/12 & 0/12 & 0/12 & 0.0\% \\
H-JEPA (adapted) & 0/12 & 0/12 & 0/12 & 0/12 & 0/12 & 0.0\% \\
V-JEPA 2-AC (1B) & 0/12 & 0/12 & 0/12 & 0/12 & 0/12 & 0.0\% \\
$\pi_{0.5}$ & \textbf{12/12} & \textbf{9/12} & 2/12 & \textbf{10/12} & 1/12 & 56.7\% \\
Ours & 9/12 & \textbf{9/12} & \textbf{9/12} & 7/12 & \textbf{5/12} & \textbf{65.0\%} \\
\bottomrule
\end{tabular}
\end{table}

\Cref{tab:droid} (\cref{fig:droid}) compares against three direct world-model planners (adapted LeWM, adapted H-JEPA, zero-shot V-JEPA 2-AC~\cite{vjepa2}) and zero-shot $\pi_{0.5}$~\cite{pi05}. All direct world-model planners fail every layout: V-JEPA 2-AC servos the empty gripper near the goal without lifting the cube and diverges on other scenes. With the same adapted LeWM, our controller solves most layouts across all five tasks. Against zero-shot $\pi_{0.5}$ (dual cameras, proprioception, language prompts), our single-camera controller scores higher overall and leads on two-stage sequencing (\cref{app:droid}).

\section{Conclusion}
\label{sec:conclusion}
Reaching a goal a whole episode away with a world model requires knowing where to go and how to act along the way. Current methods answer both by adding learning: world-action models, hierarchies, subgoal models or inverse dynamics. We show that this is not needed. An action-free diffusion planner says where to go, and a frozen world model says how to act through its own predictions and derivatives. Nothing is trained on top of either, and each can be replaced independently. Two quantities computed at inference make this recoupling work in a learned latent space: the planner's sample spread tells the controller which directions matter, and the window Jacobian splits the mismatch into a free and a reducible part, setting adaptive reach and route choice while giving the Gauss--Newton step directly. Across four simulated environments this achieves the highest mean success rate and stays strong across tasks once embedded in a full control loop with route switching and replanning, improves recovery from mid-episode kicks, and the same framework (adapted for 5\,Hz 3D control) performs comparably to $\pi_{0.5}$ on a DROID 3D manipulation suite.

The method inherits the limits of the world model. It needs predictions whose response to the actions can be linearised, latent distances that are meaningful along a path, and dynamics that are close to deterministic. The linearisation is local and the model-error correction assumes a slowly varying drift. The precision floor and covariance rank are set per environment. The evaluation covers four simulated environments and a DROID tabletop benchmark in simulation. Better world models plug in directly, and extending the residual split to stochastic dynamics and to progress measures beyond the planner's spread are the natural next steps.

\begin{ack}
C. Cornelissen is funded by the Flanders AI Research programme.
\end{ack}

\bibliographystyle{abbrvnat}
\bibliography{refs}

\newpage
\appendix

\Cref{app:results} presents additional empirical results, runtime breakdowns, and sensitivity analyses, followed by the experimental protocol and baseline specifications (\cref{app:protocol}). \Cref{app:notation} fixes notation and units for the implementation details (\cref{app:implementation}) and local theoretical analysis (\cref{app:theory}).

\section{Additional results}
\label{app:results}

Unless noted otherwise, all experiments below use the held-out evaluation split (three seeds, 150 episodes per environment), an episode budget of $2H$ physical steps, the frozen $\Sigma$-LeWM world model, and the default stall-only settings in \cref{tab:controller-settings}. Reported $\pm$ ranges give the sample standard deviation across the three seeds (averaging environments per seed before taking the multi-environment mean and SD).

\subsection{Progress along the path and latent distance to the goal}
\label{app:distance}

\begin{figure}[!htbp]
  \centering
  \includegraphics[width=\linewidth]{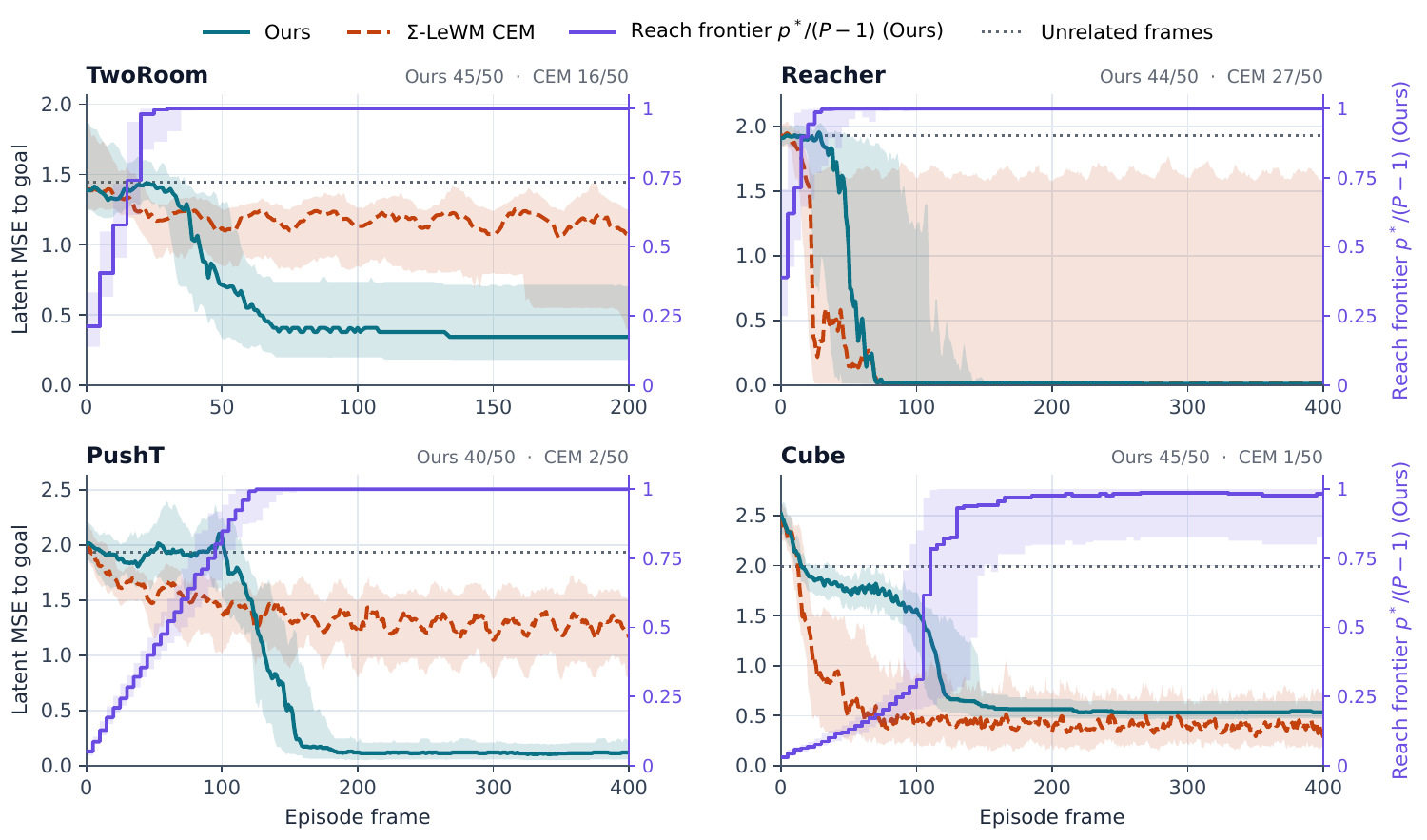}
  \caption{%
    Latent MSE to the goal (left axis) and selected frontier target fraction (right axis) over closed-loop rollouts from a diagnostic seed-62 run. Curves show medians with interquartile bands; the dotted line marks the median distance between unrelated frames. Values are held constant after first success.%
  }
  \label{fig:latent-progress}
\end{figure}

\Cref{fig:latent-progress} compares how the latent distance to the goal evolves during closed-loop rollouts of direct goal-shooting CEM and our controller. The purple step curve tracks where along the path our controller is aiming; it can occasionally step back when the controller switches routes or redraws.

Raw latent distance to the goal behaves very differently across tasks. On Reacher, median latent distance drops near zero for both methods, while CEM's upper quartile stalls near the unrelated-frame baseline. On TwoRoom, our controller steadily reduces distance through mid-episode while CEM stays elevated; on PushT, raw distance stays flat early while our controller advances along the path, and CEM reduces latent distance noticeably yet still fails on almost every task.

Cube shows the sharpest disconnect: CEM finishes with a \emph{lower} median latent distance to the goal than our controller while solving only 1 of 50 tasks. Inspecting those rollouts reveals why: in most episodes (44 of 50), CEM moves the robot arm straight toward the goal pose while leaving the cube essentially untouched. Following intermediate latent paths avoids this shortcut.

\subsection{Execution budget}
\label{app:budget}

\begin{figure}[tbp]
  \centering
  \includegraphics[width=\linewidth]{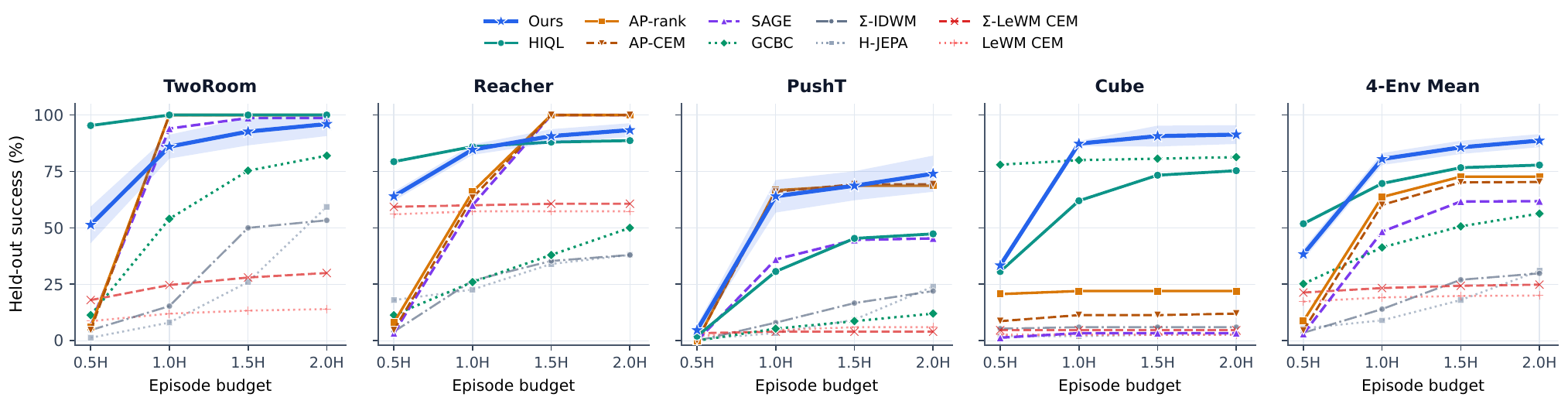}
  \caption{%
    Success rate as a function of execution budget up to $2H$ for the methods in \cref{tab:main-results}, obtained by truncating rollouts at earlier cutoffs. Shaded bands show $\pm 1$ SD across seeds.%
  }
  \label{fig:budget-eval}
\end{figure}

\begin{figure}[tbp]
  \centering
  \includegraphics[width=0.92\linewidth]{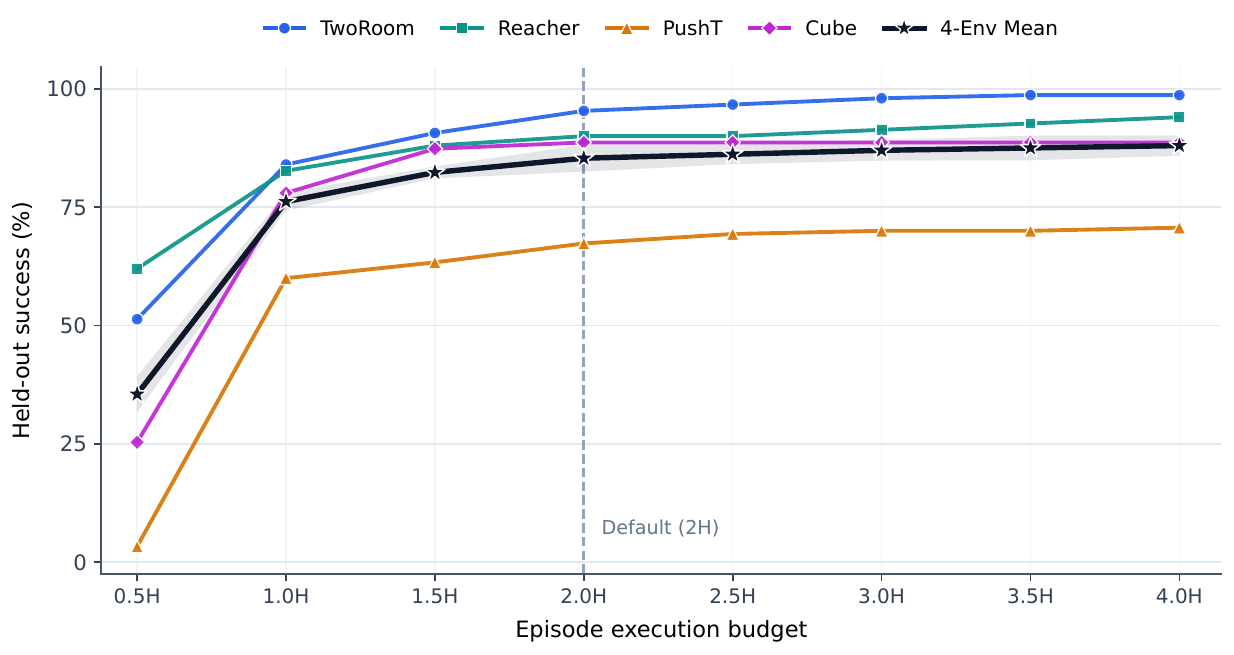}
  \caption{%
    Success rate of our stall-only controller when extending the budget to $4H$ (separate single-pass V100 rollout). The shaded band shows $\pm 1$ SD of the four-environment mean; the dashed line marks the default $2H$ budget.%
  }
  \label{fig:ours-budget-4h}
\end{figure}

\Cref{fig:budget-eval} measures how quickly each method solves the tasks as the episode budget grows from $0.5H$ to $2H$ (since $H$ is the demonstration length, faster solutions are possible). By $1H$, our controller already exceeds HIQL's final $2H$ score, and it continues climbing smoothly through $2H$. By contrast, direct goal-CEM barely improves as the budget grows, confirming that its failures are not simply caused by running out of time.

To check whether $2H$ cuts off slow completions, \cref{fig:ours-budget-4h} extends the rollout horizon to $4H$ in a separate pass. Doubling the budget adds fewer than three percentage points overall: Cube stays flat, and the other three environments gain only a few points. The default $2H$ budget therefore captures nearly all tasks the controller can solve.

\subsection{Waypoint density}
\label{app:waypoints}

\begin{figure}[tbp]
  \centering
  \includegraphics[width=0.92\linewidth]{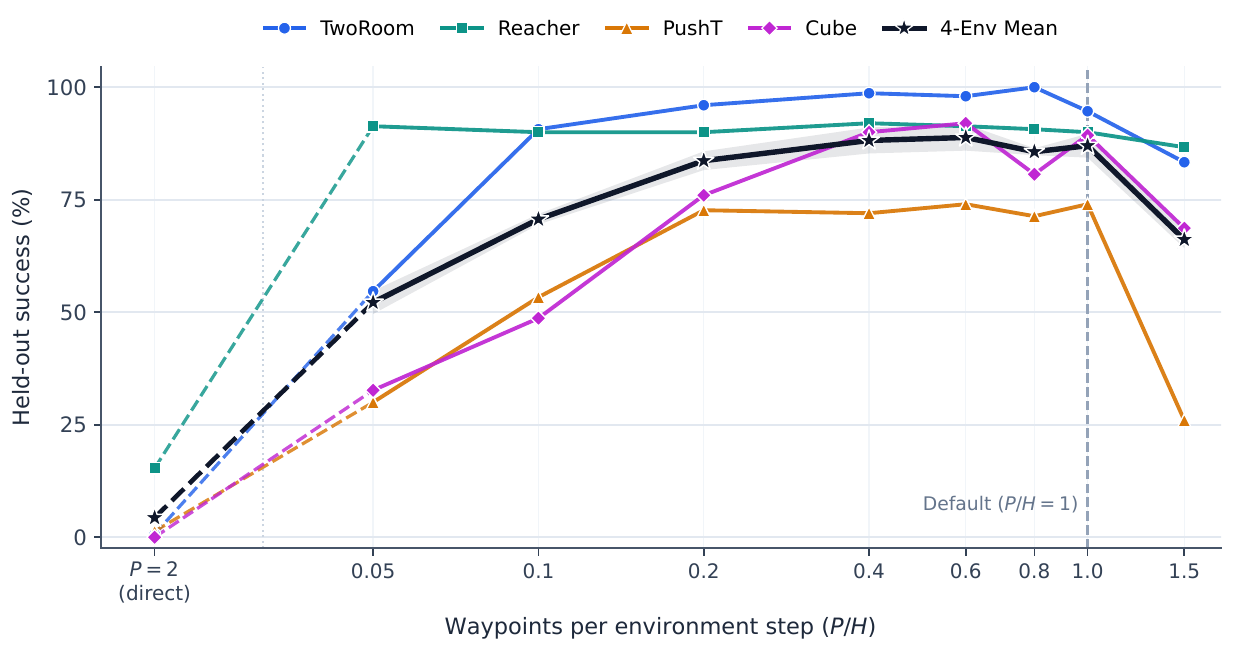}
  \caption{%
    Sensitivity of our controller to waypoint density $P/H$. The leftmost point ($P = 2$) removes all intermediate waypoints and tracks a straight line. The shaded band shows $\pm 1$ SD of the four-environment mean; the dashed line marks the default $P/H = 1$.%
  }
  \label{fig:waypoint-analysis}
\end{figure}

\Cref{fig:waypoint-analysis} varies the number of waypoints $P$ generated by the path prior relative to the horizon $H$. Removing intermediate waypoints altogether ($P = 2$) causes accuracy to collapse to 4\%, confirming that the controller relies on the path prior rather than straight-line interpolation. Even very sparse waypoints quickly restore performance on Reacher, TwoRoom, and PushT, while Cube benefits from finer paths.

Across a wide middle range ($P/H$ from 0.4 to 1.0), mean success stays nearly flat around 86--89\%. Pushing past the path prior's training range ($P/H = 1.5$) degrades performance, mainly on PushT. Note that changing $P$ varies both path-prior conditioning and waypoint spacing together, so this curve reflects overall sensitivity to path resolution.

\subsection{Efficiency and runtime breakdown}
\label{app:efficiency}

\begin{figure}[tbp]
  \centering
  \includegraphics[width=0.92\linewidth]{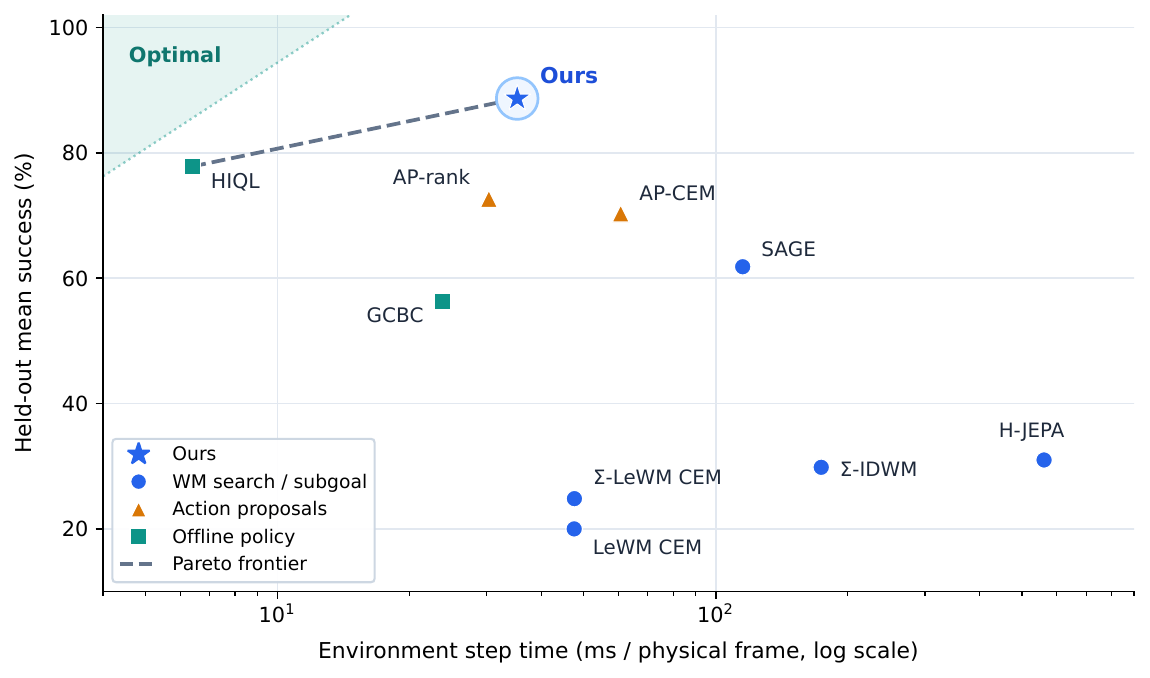}
  \caption{%
    Success rate versus compute time per physical frame for the methods in \cref{tab:main-results}. Periodic planners and action-chunk policies are amortised over their execution cadence; the dashed line marks the Pareto frontier.%
  }
  \label{fig:pareto-timing}
\end{figure}

\begin{figure}[tbp]
  \centering
  \includegraphics[width=0.92\linewidth]{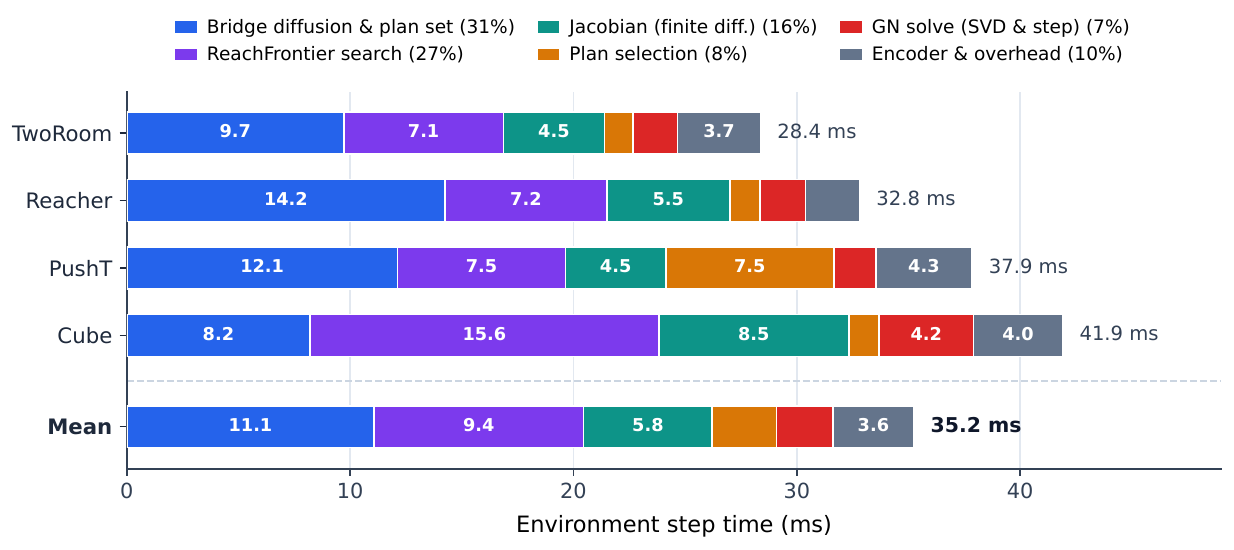}
  \caption{%
    Per-component runtime breakdown for our controller across environments and their mean. Path sampling and precision construction are amortised across redraws; all other stages run at each five-frame control step.%
  }
  \label{fig:timing-breakdown}
\end{figure}

\Cref{fig:pareto-timing} compares accuracy against per-frame runtime across the main baselines. HIQL is the fastest method overall, while our controller achieves the highest accuracy at 35\,ms per frame, placing the two on the accuracy--latency Pareto frontier. Direct goal-CEM and hierarchical search methods are both slower and substantially less accurate.

Breaking down our controller's runtime (\cref{fig:timing-breakdown}), amortised path sampling and precision construction account for the largest share, followed by the reach frontier and finite-difference Jacobians. Route selection takes longer on PushT because it uses low-rank spread precision during selection, while Cube's higher-dimensional action space increases Jacobian and frontier cost.

\subsection{Cadence and action-search controls}
\label{app:rate-matched}

A natural question is whether direct goal-CEM fails simply because it replans every 25 frames rather than every 5 frames. \Cref{tab:rate-matched-cem} tests this on the development split: increasing CEM's replanning rate to match ours leaves performance nearly unchanged, and even scoring the best point along the rollout window adds only a few points. Replanning more frequently does not solve long-horizon shooting on its own; giving CEM our reach-frontier waypoints does (\cref{tab:frontier-cem}).

\begin{table}[tbp]
\centering
\caption{Goal-directed CEM with native (25-frame) versus rate-matched (5-frame) replanning on the development split, alongside the held-out native baseline from \cref{tab:main-results}.}
\label{tab:rate-matched-cem}
\footnotesize
\setlength{\tabcolsep}{4pt}
\begin{tabular}{@{}llrrrrrr@{}}
\toprule
Split & $\Sigma$-LeWM Goal-CEM variant & TwoRoom & Reacher & PushT & Cube & Mean & ms \\
\midrule
Held-out & Native (25-frame cadence) & 30.0{\scriptsize$\pm$3.5} & 60.7{\scriptsize$\pm$6.1} & 4.0{\scriptsize$\pm$3.5} & 4.7{\scriptsize$\pm$3.1} & 24.8 & 47.6 \\
\midrule
Dev & Native (25-frame cadence) & 29.3{\scriptsize$\pm$3.1} & 61.3{\scriptsize$\pm$6.1} & 6.0{\scriptsize$\pm$2.0} & 4.7{\scriptsize$\pm$3.1} & 25.3 & -- \\
Dev & Rate-matched, terminal cost (5-frame) & 35.3{\scriptsize$\pm$6.4} & 57.3{\scriptsize$\pm$4.2} & 4.7{\scriptsize$\pm$1.2} & 5.3{\scriptsize$\pm$4.2} & 25.7 & -- \\
Dev & Rate-matched, best point (5-frame) & 34.0{\scriptsize$\pm$5.3} & 68.0{\scriptsize$\pm$7.2} & 8.7{\scriptsize$\pm$1.2} & 6.7{\scriptsize$\pm$3.1} & 29.3 & -- \\
\bottomrule
\end{tabular}
\end{table}

\begin{table}[tbp]
\centering
\caption{Frontier-guided CEM versus our Gauss--Newton controller. Both CEM variants track our reach-frontier targets and differ only in whether they score rollouts with spread precision or isotropic $L_2$ cost. Latency (ms/frame) compares matched non-redraw control steps.}
\label{tab:frontier-cem}
\footnotesize
\setlength{\tabcolsep}{4pt}
\begin{tabular}{@{}lrrrrrr@{}}
\toprule
Frontier controller & TwoRoom & Reacher & PushT & Cube & Mean & ms \\
\midrule
Frontier CEM (spread cost) & 90.0{\scriptsize$\pm$7.2} & 90.0{\scriptsize$\pm$2.0} & 74.0{\scriptsize$\pm$8.0} & 56.0{\scriptsize$\pm$6.0} & 77.5{\scriptsize$\pm$4.8} & 78.3 \\
Frontier CEM (isotropic cost) & 95.3{\scriptsize$\pm$3.1} & 92.7{\scriptsize$\pm$2.3} & \textbf{75.3}{\scriptsize$\pm$12.7} & 55.3{\scriptsize$\pm$7.6} & 79.7{\scriptsize$\pm$5.6} & -- \\
Gauss--Newton (ours, stall only) & 94.7{\scriptsize$\pm$4.2} & 90.0{\scriptsize$\pm$2.0} & 74.0{\scriptsize$\pm$8.7} & 89.3{\scriptsize$\pm$1.2} & 87.0{\scriptsize$\pm$2.6} & \textbf{30.5} \\
Gauss--Newton (ours, full) & \textbf{96.0}{\scriptsize$\pm$5.3} & \textbf{93.3}{\scriptsize$\pm$3.1} & 74.0{\scriptsize$\pm$8.0} & \textbf{91.3}{\scriptsize$\pm$4.2} & \textbf{88.7}{\scriptsize$\pm$2.9} & -- \\
\bottomrule
\end{tabular}
\end{table}

\Cref{tab:frontier-cem} compares frontier-guided CEM against our Gauss--Newton tracker. Both CEM variants perform on par with Gauss--Newton on the three lower-dimensional tasks, but fall sharply behind on Cube's higher-dimensional action space while running more than twice as slowly.

\subsection{World-model and path-prior swap}
\label{app:wm-swap}

To check how much performance depends on the choice of world model, \cref{tab:wm-swap} compares vanilla LeWM~\cite{lewm} against $\Sigma$-LeWM across native CEM, Anchored Planning (AP-CEM and AP-rank), and our controller (with path priors trained in each world model's latent space and identical controller settings). Moving from vanilla LeWM to $\Sigma$-LeWM improves every method: AP-CEM and AP-rank both rise substantially, yet our controller remains well ahead of both on the matched $\Sigma$-LeWM world model. On vanilla LeWM, retrieval-based AP-rank and AP-CEM achieve higher four-environment means than our controller---driven by TwoRoom, where vanilla LeWM's noisy local dynamics hurt derivative tracking---while our controller still more than doubles native CEM overall and leads on Cube.

The remaining gap between vanilla LeWM and $\Sigma$-LeWM for our controller comes mainly from TwoRoom, where vanilla LeWM's local dynamics are much noisier: diagnostic rollouts show one-step prediction errors roughly six times larger relative to the step size than under $\Sigma$-LeWM, and neither tuning the variance floor nor switching to isotropic weights recovers performance. Because swapping the world model also replaces its latent-space path prior, \cref{tab:wm-swap} reflects the dynamics model and prior together.

\begin{table}[!htbp]
\centering
\caption{World-model comparison between vanilla LeWM and $\Sigma$-LeWM across all four environments (controller settings identical across world models).}
\label{tab:wm-swap}
\small
\setlength{\tabcolsep}{4pt}
\begin{tabular}{llrrrrr}
\toprule
World model & Controller & TwoRoom & Reacher & PushT & Cube & Mean \\
\midrule
\multirow{4}{*}{LeWM}
 & CEM & 14.0{\scriptsize$\pm$3.5} & 57.3{\scriptsize$\pm$5.0} & 6.0{\scriptsize$\pm$6.9} & 2.7{\scriptsize$\pm$1.2} & 20.0{\scriptsize$\pm$3.5} \\
 & AP-CEM & 40.7{\scriptsize$\pm$11.0} & \textbf{100.0}{\scriptsize$\pm$0.0} & 67.3{\scriptsize$\pm$7.6} & 3.3{\scriptsize$\pm$1.2} & 52.8{\scriptsize$\pm$3.8} \\
 & AP-rank & \textbf{100.0}{\scriptsize$\pm$0.0} & \textbf{100.0}{\scriptsize$\pm$0.0} & 54.0{\scriptsize$\pm$8.0} & 17.3{\scriptsize$\pm$4.2} & 67.8{\scriptsize$\pm$2.8} \\
 & Ours & 10.7{\scriptsize$\pm$4.2} & 86.7{\scriptsize$\pm$1.2} & 62.7{\scriptsize$\pm$6.4} & 30.7{\scriptsize$\pm$5.0} & 47.7{\scriptsize$\pm$3.3} \\
\midrule
\multirow{5}{*}{$\Sigma$-LeWM}
 & CEM & 30.0{\scriptsize$\pm$3.5} & 60.7{\scriptsize$\pm$6.1} & 4.0{\scriptsize$\pm$3.5} & 4.7{\scriptsize$\pm$3.1} & 24.8{\scriptsize$\pm$2.3} \\
 & AP-CEM & \textbf{100.0}{\scriptsize$\pm$0.0} & \textbf{100.0}{\scriptsize$\pm$0.0} & 69.3{\scriptsize$\pm$4.2} & 12.0{\scriptsize$\pm$5.3} & 70.3{\scriptsize$\pm$2.4} \\
 & AP-rank & \textbf{100.0}{\scriptsize$\pm$0.0} & \textbf{100.0}{\scriptsize$\pm$0.0} & 68.7{\scriptsize$\pm$9.9} & 22.0{\scriptsize$\pm$2.0} & 72.7{\scriptsize$\pm$2.5} \\
 & Ours (stall only) & 94.7{\scriptsize$\pm$4.2} & 90.0{\scriptsize$\pm$2.0} & \textbf{74.0}{\scriptsize$\pm$8.7} & 89.3{\scriptsize$\pm$1.2} & 87.0{\scriptsize$\pm$2.6} \\
 & Ours (full) & 96.0{\scriptsize$\pm$5.3} & 93.3{\scriptsize$\pm$3.1} & \textbf{74.0}{\scriptsize$\pm$8.0} & \textbf{91.3}{\scriptsize$\pm$4.2} & \textbf{88.7}{\scriptsize$\pm$2.9} \\
\bottomrule
\end{tabular}
\end{table}

\subsection{Closed-loop perturbation recovery and surprise replanning}
\label{app:perturbations}

We test closed-loop recovery under two perturbations without changing the controller or world model: continuous Gaussian action noise ($\sigma = 0.25$) across all four environments, and a sudden mid-episode object kick at frame 40 on Cube and PushT (shifting the cube sideways by $(+55, -45)$\,mm, and translating/rotating the T-block by $(+35, -25)$\,px and $+0.35$\,rad).

\begin{figure}[tbp]
\centering
\includegraphics[width=0.92\linewidth]{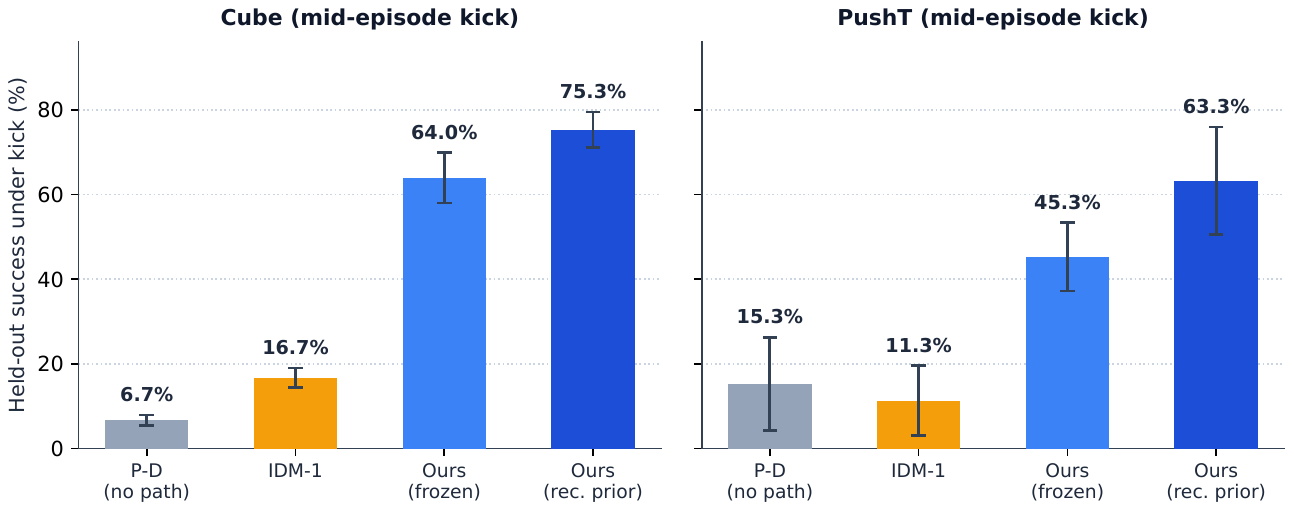}
\caption{Recovery from mid-episode object kicks on Cube (left) and PushT (right). Fine-tuning only the action-free path prior boosts our controller substantially while leaving the world model and controller unchanged.}
\label{fig:mid-kick}
\end{figure}

\Cref{tab:surprise-4env} shows that adding the prediction-residual replanning trigger ($\gamma_r = 6.5$, 3-solve cooldown, calibrated on development seeds 32, 42, and 52; \cref{sec:loop}) matches or improves success across all four environments under both nominal execution and action noise, with no retraining. Under mid-episode kicks (\cref{tab:mid-kick,fig:mid-kick}), waiting for a stall is too slow on Cube, whereas surprise replanning immediately redraws a path from the displaced state. Even with the frozen demonstration prior, our controller outperforms both P-D and IDM-1, including IDM-1 equipped with our surprise trigger, route switching, and dynamic reach.

Because the path prior and controller are decoupled, recovery can be improved further from action-free data alone. Fine-tuning only the diffusion path prior on simulated post-kick latent trajectories---leaving the world model frozen and the controller untouched---raises our kick recovery substantially (\cref{tab:mid-kick,fig:mid-kick}) while keeping nominal accuracy slightly higher (92.7\% vs.\ 91.3\% on Cube and 76.7\% vs.\ 74.0\% on PushT).

\begin{table}[tbp]
\centering
\caption{Effect of adding the surprise-replanning trigger under nominal execution and continuous action noise (matched H200 runs on frozen path priors; the stall-only reference in \cref{tab:controller-comparison,tab:control-practice} uses the A40 run at 87.0\%).}
\label{tab:surprise-4env}
\scriptsize
\setlength{\tabcolsep}{3pt}
\begin{tabular}{@{}llrrrrr@{}}
\toprule
Condition & Replanning rule & TwoRoom & Reacher & PushT & Cube & Mean \\
\midrule
\multirow{2}{*}{Nominal}
 & Stall only & 94.0{\scriptsize$\pm$4.0} & 91.3{\scriptsize$\pm$3.1} & 68.7{\scriptsize$\pm$5.8} & 90.0{\scriptsize$\pm$2.0} & 86.0{\scriptsize$\pm$2.3} \\
 & Stall + surprise & \textbf{96.0}{\scriptsize$\pm$5.3} & \textbf{93.3}{\scriptsize$\pm$3.1} & \textbf{74.0}{\scriptsize$\pm$8.0} & \textbf{91.3}{\scriptsize$\pm$4.2} & \textbf{88.7}{\scriptsize$\pm$2.9} \\
\midrule
\multirow{2}{*}{Action noise}
 & Stall only & \textbf{92.0}{\scriptsize$\pm$2.0} & 90.7{\scriptsize$\pm$2.3} & 64.7{\scriptsize$\pm$13.0} & 82.0{\scriptsize$\pm$3.5} & 82.3{\scriptsize$\pm$2.6} \\
 & Stall + surprise & \textbf{92.0}{\scriptsize$\pm$4.0} & \textbf{92.7}{\scriptsize$\pm$1.2} & \textbf{66.7}{\scriptsize$\pm$8.1} & \textbf{86.7}{\scriptsize$\pm$8.3} & \textbf{84.5}{\scriptsize$\pm$4.8} \\
\bottomrule
\end{tabular}
\end{table}

\begin{table}[tbp]
\centering
\caption{Success rate (\%) under mid-episode object kicks on Cube and PushT. ``IDM-1 (+ surprise \& switch)'' reports the strongest of three IDM-1 variants equipped with our surprise trigger, route switching, and dynamic reach.}
\label{tab:mid-kick}
\scriptsize
\setlength{\tabcolsep}{4pt}
\begin{tabular}{@{}llrr@{}}
\toprule
Path prior & Controller & Cube & PushT \\
\midrule
None & P-D & 6.7{\scriptsize$\pm$1.2} & 15.3{\scriptsize$\pm$11.0} \\
\midrule
\multirow{4}{*}{Frozen demo prior}
 & IDM-1 (native) & 16.7{\scriptsize$\pm$2.3} & 11.3{\scriptsize$\pm$8.3} \\
 & IDM-1 (+ surprise \& switch) & 40.0{\scriptsize$\pm$0.0} & 31.3{\scriptsize$\pm$6.1} \\
 & Ours (stall only) & 9.3{\scriptsize$\pm$3.1} & \textbf{48.0}{\scriptsize$\pm$6.0} \\
 & Ours (full) & \textbf{64.0}{\scriptsize$\pm$6.0} & 45.3{\scriptsize$\pm$8.1} \\
\midrule
\multirow{3}{*}{Recovery prior (action-free)}
 & IDM-1 (native) & 19.3{\scriptsize$\pm$4.2} & 8.0{\scriptsize$\pm$3.5} \\
 & IDM-1 (+ surprise \& switch) & 40.0{\scriptsize$\pm$7.2} & 25.3{\scriptsize$\pm$3.1} \\
 & Ours (full) & \textbf{75.3}{\scriptsize$\pm$4.2} & \textbf{63.3}{\scriptsize$\pm$12.7} \\
\bottomrule
\end{tabular}
\end{table}

\subsection{Mechanism controls: pacing, reach frontier, and window covariance}
\label{app:heldout-ablations}

Four held-out controls supplement \cref{tab:controller-comparison,tab:control-practice} and \cref{app:planset}.

\paragraph{Fixed pace and matched-density IDM-1.}
For the \emph{Tuned fixed pace} row of \cref{tab:control-practice}, we swept fixed waypoint step sizes per environment on development data and evaluated each task's best pace on the held-out split. Even with per-task tuning, fixed pacing remains well behind adaptive pacing, and no single fixed pace transfers across tasks: a fast pace that works on PushT fails on Cube, while Cube's slow pace stalls PushT. For the \emph{Total residual} row, we use a single shared tolerance across all four environments, whereas the reducible-residual $\chi^2_{r_A}$ rule sets the tolerance directly from the action-space rank $r_A$. For IDM-1, which queries paths at half our waypoint density by default, testing a matched-density control ($P = H$ with proportionally scaled lookahead) leaves overall accuracy essentially unchanged, and adding route switching or frontier targets does not close the PushT gap.

\paragraph{Reach-frontier endpoint and budget controls.}
\Cref{tab:reach-controls} tests bypassing the reach frontier altogether by always aiming at the goal endpoint ($p^* = P - 1$) or halfway along the remaining path, and sweeps the step budget $b$ around the default $0.5\sqrt{\tau m}$. Fixed lookahead fractions collapse across every environment---including TwoRoom and Reacher, where the adaptive frontier selects the goal endpoint on only about a quarter of active control steps (and on 3\% of steps on Cube). Scaling $b$ produces a clean unimodal peak at the default $0.5\sqrt{\tau m}$.

\begin{table}[tbp]
\centering
\caption{Reach-frontier endpoint and step-budget controls across all four environments (full controller, $\gamma_r = 6.5$). The default row is a matched within-job rerun; 1--3 episode differences on Cube relative to \cref{tab:main-results} reflect simulator/GPU run-to-run variance.}
\label{tab:reach-controls}
\scriptsize
\setlength{\tabcolsep}{4pt}
\begin{tabular}{@{}lrrrrr@{}}
\toprule
Controller variant & TwoRoom & Reacher & PushT & Cube & Mean \\
\midrule
Adaptive frontier ($b = 0.5\sqrt{\tau m}$, default) & \textbf{96.0}{\scriptsize$\pm$5.3} & \textbf{93.3}{\scriptsize$\pm$3.1} & \textbf{74.0}{\scriptsize$\pm$8.0} & \textbf{93.3}{\scriptsize$\pm$3.1} & \textbf{89.2}{\scriptsize$\pm$2.8} \\
\midrule
Always aim at goal ($p^* = P - 1$) & 18.0{\scriptsize$\pm$6.9} & 23.3{\scriptsize$\pm$4.2} & 3.3{\scriptsize$\pm$4.2} & 4.0{\scriptsize$\pm$2.0} & 12.2{\scriptsize$\pm$0.8} \\
Half remaining path & 37.3{\scriptsize$\pm$6.4} & 51.3{\scriptsize$\pm$5.8} & 12.0{\scriptsize$\pm$3.5} & 3.3{\scriptsize$\pm$1.2} & 26.0{\scriptsize$\pm$2.3} \\
\midrule
Budget $b = 0.25\sqrt{\tau m}$ & 90.0{\scriptsize$\pm$2.0} & 88.0{\scriptsize$\pm$2.0} & 62.7{\scriptsize$\pm$4.2} & 92.7{\scriptsize$\pm$5.0} & 83.3{\scriptsize$\pm$2.0} \\
Budget $b = 1.0\sqrt{\tau m}$ & 72.0{\scriptsize$\pm$8.7} & 92.7{\scriptsize$\pm$4.2} & 61.3{\scriptsize$\pm$4.6} & 76.7{\scriptsize$\pm$2.3} & 75.7{\scriptsize$\pm$2.4} \\
Budget $b = 2.0\sqrt{\tau m}$ & 37.3{\scriptsize$\pm$4.2} & 68.7{\scriptsize$\pm$12.1} & 52.0{\scriptsize$\pm$8.7} & 32.7{\scriptsize$\pm$3.1} & 47.7{\scriptsize$\pm$2.8} \\
\bottomrule
\end{tabular}
\end{table}

\paragraph{Per-waypoint vs.\ joint cross-time window covariance.}
Our implementation computes low-rank covariance per waypoint (block-diagonal across time; \cref{app:planset}). \Cref{tab:window-cov} compares this against computing a single joint low-rank factor directly over the stacked $\tau$-step window ($\R^{\tau n \times \tau n}$). Across all four environments, per-waypoint covariance achieves substantially higher accuracy while precomputing factors once per redraw: with $K = 25$ samples, a joint factor spreads at most $r \le 24$ directions across all $\tau n$ stacked coordinates, whereas per-waypoint precision retains $r$ local cross-dimension directions at every anchor.

\begin{table}[tbp]
\centering
\caption{Per-waypoint block-diagonal precision versus joint cross-time window low-rank covariance ($\gamma_r = 6.5$). Per-waypoint uses each task's default rank ($r = 0$ on TwoRoom/Reacher, $r = 8$ on PushT, $r = 16$ on Cube) from a matched within-job rerun (1--3 episode differences on PushT/Cube vs.\ \cref{tab:main-results} reflect run-to-run variance); joint window reports the strongest tested rank per environment.}
\label{tab:window-cov}
\scriptsize
\setlength{\tabcolsep}{4pt}
\begin{tabular}{@{}lrrrr@{}}
\toprule
Precision factorisation & TwoRoom & Reacher & PushT & Cube \\
\midrule
Per-waypoint block-diagonal (ours) & \textbf{96.0}{\scriptsize$\pm$5.3} & \textbf{93.3}{\scriptsize$\pm$3.1} & \textbf{74.7}{\scriptsize$\pm$3.1} & \textbf{93.3}{\scriptsize$\pm$6.1} \\
Joint cross-time window & 77.3{\scriptsize$\pm$6.4} & 81.3{\scriptsize$\pm$7.0} & 69.3{\scriptsize$\pm$3.1} & 70.7{\scriptsize$\pm$8.3} \\
\bottomrule
\end{tabular}
\end{table}

\subsection{DROID 3D manipulation setup and baseline details}
\label{app:droid}

\begin{figure}[tbp]
\centering
\includegraphics[width=0.96\linewidth]{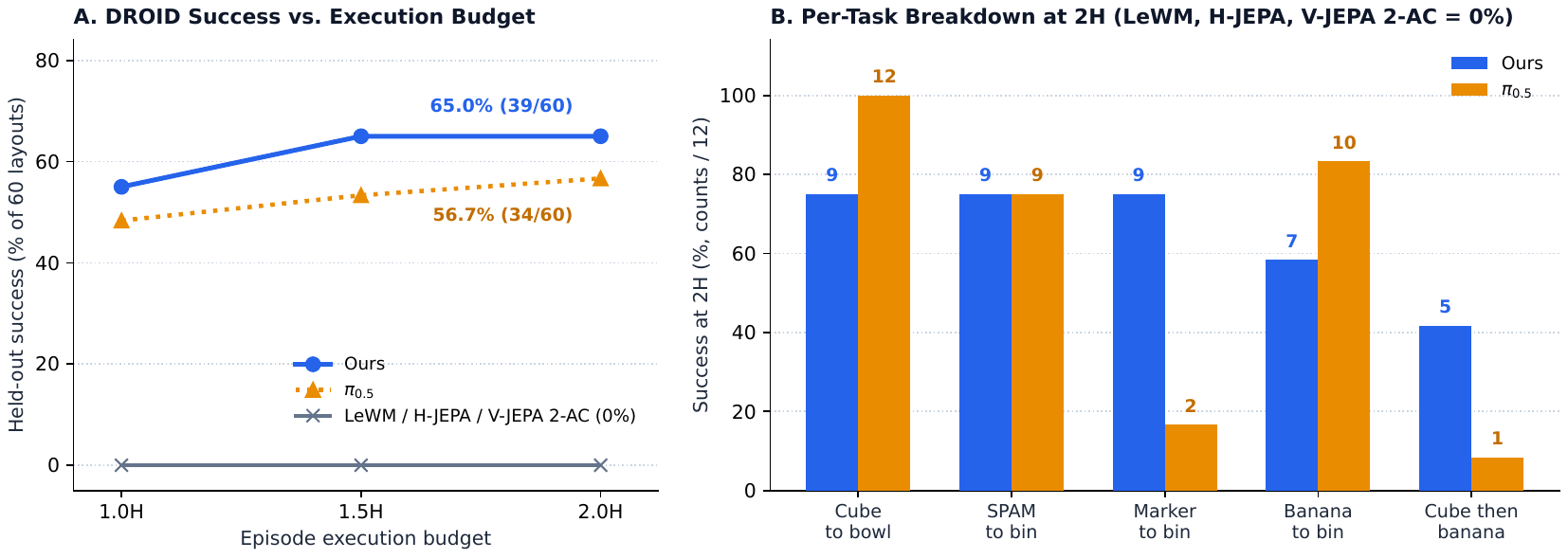}
\caption{DROID benchmark across execution budgets (left) and per-task breakdown at $2H$ (right) across the five tasks. Direct world-model planners score zero. Our controller improves monotonically with budget and leads $\pi_{0.5}$ on distractor disambiguation and two-stage sequencing.}
\label{fig:droid}
\end{figure}

Our 3D manipulation suite (\cref{sec:exp-droid}) runs in Isaac Lab on a Franka Panda arm across three tabletop scenes (\cref{fig:environments}b), covering five tasks: cube-to-bowl, SPAM-to-bin and marker-to-bin with distractors, banana-to-bin, and a two-stage cube-then-banana sequence. \Cref{tab:droid,fig:droid} report cumulative success over the episode budget (horizon and controller settings are listed in \cref{tab:controller-settings}). Under a stricter final-rest criterion---requiring the target object to remain stably contained at the end of the rollout without disturbing distractors---our controller keeps nearly all of its completions (a single regression), whereas $\pi_{0.5}$ loses half of its completions because continuing to act without a goal-image stop condition often nudges objects out of place.

\paragraph{World model, path prior, and controller.}
We adapt the pretrained DROID LeWM world model (single external RGB view, Cartesian delta plus gripper actions) on Isaac Lab scene demonstrations while excluding all evaluation layouts, then freeze it for planning. Following H-JEPA~\cite{hjepa}, DROID LeWM adaptation includes an auxiliary inverse-dynamics (IDM) loss alongside SIGReg to prevent feature collapse and preserve action-relevant object features. Action-free diffusion path priors train on the encoded observation trajectories alone. Our controller uses the same decoupled Gauss--Newton structure with settings adapted to the 3D tabletop domain (\cref{tab:controller-settings}), including a demonstration-statistics Gaussian action prior and diagonal-Mahalanobis route switching.

\paragraph{Baselines.}
Scene-adapted LeWM (AdamW action shooting) and H-JEPA ($L_2$ shooting) run on the same adapted models and fail to solve any layout. Zero-shot V-JEPA 2-AC (CEM) also fails every layout, moving the empty gripper toward the goal pose without grasping the target object. Zero-shot $\pi_{0.5}$ receives both external and wrist cameras, proprioception, and language prompts; it performs strongly on unambiguous single-object scenes early in the episode, but struggles when distractors or multi-stage sequencing are required.

\section{Experimental protocol and baselines}
\label{app:protocol}

\subsection{Environments, world models, splits, and statistics}
\label{app:env-protocol}

\begin{figure}[tbp]
\centering
\includegraphics[width=\linewidth]{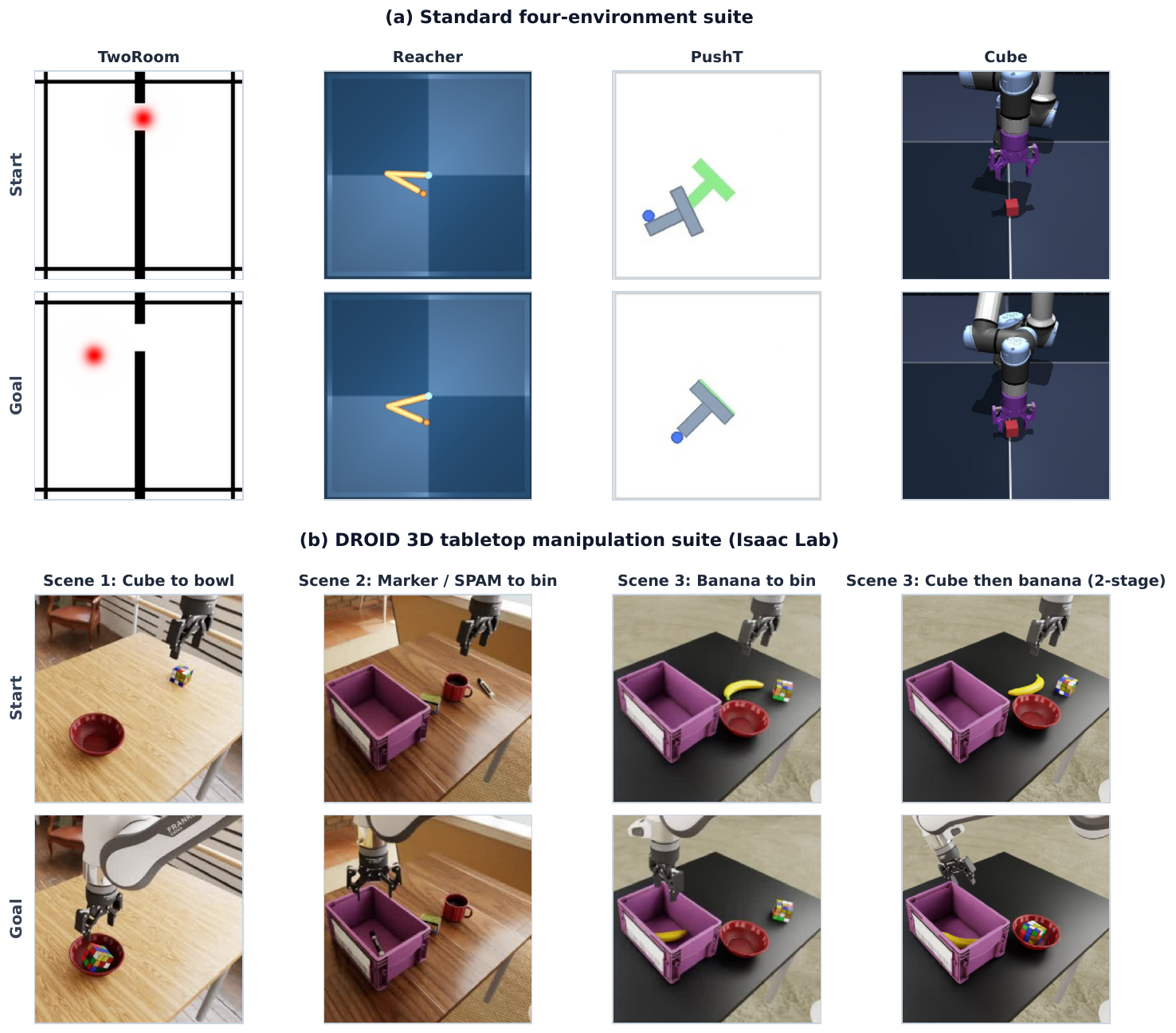}
\caption{Visual overview of the evaluated environments (start and goal observations). (a) Standard four-environment suite: TwoRoom, Reacher, PushT, and Cube. (b) DROID 3D tabletop manipulation suite in Isaac Lab across three scenes, including distractor scenes and the two-stage sequence task (Cube then banana).}
\label{fig:environments}
\end{figure}

\Cref{tab:env-specs} summarises the four simulated control environments, action dimensions, horizons, and physical success criteria, and \cref{fig:environments} shows representative start and goal observations for both the four-environment benchmark and the DROID 3D manipulation setups. All four standard tasks render $224 \times 224$ RGB frames and pack five physical actions into one world-model step. Success is checked after every frame, ending an episode on first success or at budget $2H$.

\begin{table}[tbp]
\centering
\caption{Environment specifications, goal offsets $H$, budgets $2H$, and physical success criteria. Packed model action dimension $m$ equals five times the physical action dimension.}
\label{tab:env-specs}
\scriptsize
\setlength{\tabcolsep}{2.5pt}
\begin{tabularx}{\linewidth}{@{}llccc>{\raggedright\arraybackslash}X@{}}
\toprule
Environment & Simulator ID & Phys./$m$ & $H$ & Budget & Physical success predicate \\
\midrule
TwoRoom & \texttt{swm/TwoRoom-v1} & 2 / 10 & 100 & 200 & agent position $< 16$\,px of goal \\
Reacher & \texttt{swm/ReacherDMControl-v0} & 2 / 10 & 200 & 400 & all joints $|q_i - q_{g,i}| < 0.05$\,rad \\
PushT & \texttt{swm/PushT-v1} & 2 / 10 & 200 & 400 & Euclidean norm of joint 4-D agent+block pos.\ error $< 20$\,px, shortest wrapped angle $< \pi/9$ \\
Cube & \texttt{swm/OGBCube-v0} (single) & 5 / 25 & 200 & 400 & cube $\le 4$\,cm and EE $\le 4$\,cm (3-D, same frame) \\
\bottomrule
\end{tabularx}
\end{table}

\paragraph{World models and training exposure.}
Primary experiments use $\Sigma$-LeWM~\cite{zu2026sigma}: a ViT-Tiny encoder ($n = 192$) paired with a 6-layer autoregressive transformer predictor operating on five-frame packed actions. At each control step, our tracker seeds its rollout from the latest observed frame. On Reacher, PushT, and Cube we use public pretrained $\Sigma$-LeWM checkpoints whose training sets overlap the evaluation pools; on TwoRoom we use a checkpoint trained with all evaluation episodes excluded. \Cref{tab:wm-swap} also tests published vanilla LeWM~\cite{lewm} checkpoints.

\paragraph{Evaluation splits and statistical reporting.}
Before training any path prior or same-latent baseline, we reserve a pool of evaluation episodes per environment so none enter their training or validation sets. AP-rank and AP-CEM exclude evaluation episodes from their retrieval index at test time; SAGE and H-JEPA use episode-reserved retrains on TwoRoom and Reacher and public checkpoints on PushT and Cube.

Tasks are $(o_{\text{start}}, o_{\text{start}+H})$ pairs drawn from the reserved pool (excluding trivially solved starts), using seeds $\{32, 42, 52\}$ for development tuning and $\{62, 72, 82\}$ for held-out evaluation. Start--goal pairs are strictly disjoint across splits; parent episodes are disjoint on TwoRoom, Reacher, and Cube, while PushT reuses some reserved parent episodes at shifted start frames due to the smaller pool of long trajectories. Reported $\pm$ ranges give the sample SD across the three evaluation seeds for fixed checkpoints (averaging environments per seed before taking the multi-environment mean and SD). Rerunning the exact same controller across different GPU architectures (V100 vs.\ A40) shifts the four-environment mean slightly (\cref{fig:ours-budget-4h}), mostly on PushT due to contact sensitivity.

\subsection{Comparison baselines}
\label{app:closest}

\Cref{tab:baselines} lists all evaluated baselines and their key settings, and \cref{tab:closest} contrasts the closest planning methods from \cref{sec:related} component by component.

\begin{table}[tbp]
\centering
\caption{Summary of evaluated baselines. ``Non-res.\ $\Sigma$-LeWM'' denotes the frozen $\Sigma$-LeWM latent cache excluding all reserved evaluation episodes; for $\Sigma$-IDWM, cadence lists high-level horizon / subgoal step / execution block in frames.}
\label{tab:baselines}
\scriptsize
\setlength{\tabcolsep}{2.5pt}
\begin{tabularx}{\linewidth}{@{}llll>{\raggedright\arraybackslash}X@{}}
\toprule
Method & Latent / WM & Training data & Cadence & Settings \\
\midrule
LeWM / $\Sigma$-LeWM CEM & LeWM / $\Sigma$-LeWM & frozen WM & 25 frames & 300 pop., 30 elites, 30 iters (9\,000 rollouts), 5-step terminal MSE \\
$\Sigma$-IDWM ($\alpha{=}0$)~\cite{idwm} & $\Sigma$-LeWM & non-res.\ $\Sigma$-LeWM & 125 / 25 / 5 & 5 subgoals (25-frame step), CEM over diffusion noise ($\alpha$: guidance scale), 5-frame block \\
H-JEPA~\cite{hjepa} & H-JEPA & retrain / public & hierarchical & depths 3 (TwoRoom), 2 (Reacher, PushT), 4 (Cube) \\
AP-rank / AP-CEM~\cite{anchored} & $\Sigma$-LeWM & index (eval excl.) & 5 frames & 8 retrieved records; target 1 block past nearest match; CEM 9\,000 rollouts \\
SAGE~\cite{sage} & LeWM + proprio. & retrain / public & 15 / 20 / 25 & best schedule 15-frame (61.8\%; 20/25-frame: 60.8/59.0\%); beyond trained offset \\
GCBC (Diff.\ Policy)~\cite{diffusionpolicy} & $\Sigma$-LeWM & non-res.\ $\Sigma$-LeWM & 40 frames & 8-layer, 4-head, width-256 DiT, 100 denoising steps, 2-frame hist., pred.\ 10 / exec.\ 8 blocks \\
HIQL~\cite{hiql} & $\Sigma$-LeWM & non-res.\ $\Sigma$-LeWM & 5 frames & 3-layer width-512 MLPs, 10-D subgoal, $\beta_{\mathrm{AWR}}{=}3.0$, expectile 0.7, 1M steps \\
P-D & $\Sigma$-LeWM & non-res.\ $\Sigma$-LeWM & 5 frames & 4-layer width-512 res.\ MLP, 3-frame hist.\ + $z_g$ + rem.\ time, 60k steps \\
IDM-1 & $\Sigma$-LeWM & non-res.\ $\Sigma$-LeWM & 5 frames & 4-layer width-1\,024 MLP on $(z_t, z_{t+k}, k)$, $k \in [5,40]$; 8 epochs \\
IDM-w & $\Sigma$-LeWM & non-res.\ $\Sigma$-LeWM & 5 frames & 4-layer width-512 res.\ MLP, 25-frame chunk; 60k steps (Reacher step 5k) \\
Frontier CEM & $\Sigma$-LeWM & non-res.\ bridge & 5 frames & 10 rounds $\times$ 300 pop., 30 elites (3\,000 rollouts), 1 upstream pass, 0 GN steps \\
\bottomrule
\end{tabularx}
\end{table}

\paragraph{Baseline notes.}
\begin{itemize}
  \item \emph{Anchored Planning (AP-rank / AP-CEM):} Both run on the matched $\Sigma$-LeWM world model in \cref{tab:main-results} (with vanilla LeWM comparisons in \cref{tab:wm-swap}), retrieving non-evaluation dataset segments and aiming one block past the nearest match; AP-rank ranks recorded actions directly while AP-CEM searches for actions.
  \item \emph{SAGE:} Evaluated beyond its trained goal offset, with proprioceptive inputs on TwoRoom and joint states on Reacher. We tested three fixed subgoal intervals and report the best schedule (15-frame).
  \item \emph{GCBC and HIQL:} GCBC executes eight-block chunks by default; executing shorter one- or two-block chunks on PushT improves it modestly (to 20--23\%), still far behind our controller.
  \item \emph{Same-latent action heads (P-D, IDM-1, IDM-w):} P-D predicts actions directly from recent latents, $z_g$, and remaining time. IDM-1 and IDM-w track our frozen path prior at half waypoint density ($P = H/2$) with fixed lookahead and stall redraws; \cref{app:heldout-ablations} confirms matched density gives similar results.
  \item \emph{Frontier CEM:} Uses our exact reach-frontier target selection, replacing Gauss--Newton updates with CEM action search.
\end{itemize}

\begin{table}[tbp]
\centering
\caption{Component-level comparison with the closest planning methods (``WM'': world model).}
\label{tab:closest}
\footnotesize
\setlength{\tabcolsep}{3pt}
\begin{tabularx}{\linewidth}{@{}l>{\raggedright\arraybackslash}X>{\raggedright\arraybackslash}X>{\raggedright\arraybackslash}X>{\raggedright\arraybackslash}X@{}}
\toprule
Method & Learned for planning & Reference & Action recovery & Progress / timing \\
\midrule
Diffuser~\cite{diffuser} & joint state--action diffusion & states and actions & generated jointly & fixed horizon \\
LDP~\cite{xie2025ldp} & action-free latent diffusion, inverse head & generated latents & learned inverse & one step per control step \\
LeFlow~\cite{leflow} & latent flow planner, inverse head & generated latents & learned inverse, WM check & fixed \\
SAGE~\cite{sage} & subgoal generator, action prior & fixed-increment subgoals & CEM through WM & fixed schedule \\
AP~\cite{anchored} & none (retrieval index) & retrieved dataset segments & anchor ranking or CEM & fixed segment length \\
Path-following MPC~\cite{faulwasser2016path} & none (plant given) & geometric path & optimisation through plant & online progress variable \\
Ours & action-free latent path diffusion & $K$ sampled latent paths & spread-weighted GN through frozen WM & reach frontier via window Jacobian \\
\bottomrule
\end{tabularx}
\end{table}

\subsection{Configurations, controller settings, and ablation definitions}
\label{app:hyper}

\Cref{tab:experiments} maps each result in \cref{sec:experiments} and \cref{app:results} to its evaluation split and overrides, and \cref{tab:controller-settings} lists the shared and per-environment controller settings (symbols in \cref{tab:notation}).

\paragraph{Development selection and finite-difference solver.}
Per-environment precision rank, covariance mode, selection metric, and variance floor (\cref{tab:controller-settings}) were chosen on the development split. Held-out runs estimate the window Jacobian by central finite differences and solve the trust-region secular equation in single precision (keeping the small Woodbury solves in double precision), matching a double-precision autodiff reference solver closely (87.0\% vs.\ 86.5\% mean success).

\paragraph{Ablation definitions (\cref{tab:where-to-go,tab:rank-isotropic,tab:control-practice}).}
\begin{itemize}
  \item \emph{Path-prior study (\cref{tab:where-to-go}):} $K = 1$ has no neighbour spread and uses isotropic precision; single-path rows disable route switching, and the expert oracle also disables replanning.
  \item \emph{Precision and rank study (\cref{tab:rank-isotropic}):} Isotropic sets $Q = \sigma_0^{-2}I$; positive ranks use each environment's selected covariance mode and selection metric.
  \item \emph{Closed-loop ablations (\cref{tab:control-practice}):} \emph{Fixed pace} advances the window by a constant step (2 waypoints/model step) from current progress; \emph{Total residual} replaces $\ered$ with total residual $e$ under a fixed additive tolerance of 8; \emph{No switching} holds the initial medoid; \emph{No replanning} disables redraws; \emph{No model-error correction} sets $\alpha_{\mathrm{EMA}} = 0$.
\end{itemize}

\begin{table}[tbp]
\centering
\caption{Tracker settings and overrides by result. Exceptions are footnoted.}
\label{tab:experiments}
\scriptsize
\setlength{\tabcolsep}{2.5pt}
\begin{tabular}{@{}llcccccc@{}}
\toprule
Result & Split & $K$ & $N$ & $\tau, E$ & Switch & Drift & Replan \\
\midrule
\cref{tab:main-results,tab:controller-comparison} (main comparisons) & held-out$^{a}$ & 25 & 3 & 5, 1 & on & on & stall+$\gamma_r$ \\
\cref{tab:frontier-cem} (frontier CEM, solver) & held-out$^{b}$ & 25 & 3 / 0$^{b}$ & 5, 1 & on & on & stall / +$\gamma_r$ \\
\cref{tab:rate-matched-cem} (rate-matched CEM) & held-out/dev & -- & -- & -- & -- & -- & -- \\
\cref{tab:wm-swap} (world-model swap) & held-out & 25 & 3 & 5, 1 & on & on & stall / +$\gamma_r$ \\
\cref{tab:surprise-4env,tab:mid-kick} (perturbations) & held-out & 25 & 3 & 5, 1 & on & on & stall / +$\gamma_r$ \\
\cref{tab:reach-controls,tab:window-cov} (mechanism controls) & held-out & 25 & 3 & 5, 1 & on & on & stall+$\gamma_r$ \\
\cref{tab:droid} (DROID 3D manipulation) & held-out (60) & 25 & 3 & 12, 6 & on & off & stall+$\gamma_r$ \\
\cref{tab:where-to-go} (path prior) & dev & 1 / 5 / 25 & 3 & 5, 1 & on$^{c}$ & on & stall$^{d}$ \\
\cref{tab:rank-isotropic} (precision and rank) & dev & 25 & 3 & 5, 1 & on & on & stall \\
\cref{tab:control-practice} (loop ablations) & held-out & 25 & 3 & 5, 1 & varied & varied & stall / off \\
\cref{fig:latent-progress} (latent MSE / progress) & held-out$^{e}$ & 25 & 3 & 5, 1 & on & on & stall \\
\cref{fig:budget-eval,fig:pareto-timing} ($2H$ budget, accuracy vs.\ latency) & held-out & 25 & 3 & 5, 1 & on & on & stall+$\gamma_r$ \\
\cref{fig:timing-breakdown} (runtime breakdown) & held-out & 25 & 3 & 5, 1 & on & on & stall \\
\cref{fig:ours-budget-4h} ($4H$ budget pass) & held-out$^{f}$ & 25 & 3 & 5, 1 & on & on & stall \\
\cref{fig:waypoint-analysis} (waypoint density) & held-out$^{g}$ & 25 & 3 & 5, 1 & on & on & stall \\
\bottomrule
\end{tabular}
\\[2pt]
\raggedright\footnotesize
$^{a}$IDM-1/IDM-w use $P = H/2$ (\cref{app:closest}); main Ours rows include surprise replanning. $^{b}$Frontier CEM uses 0 GN updates. $^{c}$Off for single-path rows. $^{d}$Off for the expert oracle. $^{e}$Seed 62 only. $^{f}$Separate $4H$ pass. $^{g}$Sweeps $P/H \in [0.05, 1.50]$ plus $P = 2$.
\end{table}

\begin{table}[tbp]
\centering
\caption{Evaluated controller settings. Shared settings apply across all four environments; precision rank, covariance mode, variance floor, and route-selection metric vary by environment (selected on development seeds).}
\label{tab:controller-settings}
\scriptsize
\setlength{\tabcolsep}{3pt}
\begin{tabularx}{\linewidth}{@{}ll>{\raggedright\arraybackslash}X@{}}
\toprule
Quantity & Symbol & Value \\
\midrule
\multicolumn{3}{@{}l}{\textit{Shared settings}} \\
sampled paths per planner call & $K$ & 25 (50 DDIM steps, $\eta = 0$) \\
control window, executed steps & $\tau$, $E$ & 5, 1 (1 model step = 5 physical frames) \\
Gauss--Newton iterations / step & $N$ & 3 \\
action budget (step, iteration) & $b$, $b/N$ & $0.5\sqrt{\tau m}$, $b/3$ \\
window Jacobian & $M$ & causal central finite differences, $\varepsilon_{\mathrm{fd}} = 0.01$ \\
secular root solver & $\ell, \lambda$ & safeguarded Newton (single precision) with bisection fallback \\
alignment, progress windows & -- & top-8 principal subspace, $0.25P$ (both) \\
fine reach frontier & $p_\chi$ & 48 positive-offset candidates + hold; $\chi^2_{r_A}(0.99)$ \\
route selection & -- & envelope, 16 shared non-hold indices, incumbent cost margin $2\kappa_c$ \\
model-error estimator & $\alpha_{\mathrm{EMA}}$ & EMA 0.5, applied to route-selection rollout only \\
action init SD, clip (std.\ units) & -- & $\mathcal N(0, 0.001^2 I)$, $|u| \le 4$ \\
stall window, thresh., cooldown, cap & $T_s$, $\delta$ & 3 solves, 0.1 path indices, 2-solve cooldown, max 10 redraws \\
surprise-replan threshold, cooldown & $\gamma_r$ & $\norm{z_t - z_{\mathrm{pred}}}_2 > 6.5$, 3-solve cooldown (dev-calibrated; shared 10-redraw cap) \\
\midrule
\multicolumn{3}{@{}l}{\textit{Per-environment precision and selection settings}} \\
TwoRoom ($H = 100$, $m = 10$) & $r_{\mathrm{cov}}$, $\sigma_0^2$, mode, sel. & $0$, $0.05$, diagonal, scalar variance $0.05$ \\
Reacher ($H = 200$, $m = 10$) & $r_{\mathrm{cov}}$, $\sigma_0^2$, mode, sel. & $0$, $0.1$, diagonal, scalar variance $0.1$ \\
PushT ($H = 200$, $m = 10$) & $r_{\mathrm{cov}}$, $\sigma_0^2$, mode, sel. & $8$, $0.1$, diagonally deflated low-rank, low-rank precision \\
Cube ($H = 200$, $m = 25$) & $r_{\mathrm{cov}}$, $\sigma_0^2$, mode, sel. & $16$, $0.001$, unadjusted low-rank, scalar variance $0.001$ \\
DROID ($H = 84/156$, $m = 7$) & $r_{\mathrm{cov}}$, $\sigma_0^2$, $\tau/E$, $b/p_\chi$ & $8$, $0.1$, $\tau{=}12/E{=}6$, $b{=}0.25\sqrt{\tau m}$, $p_\chi{=}0.99$, $\gamma_r{=}17.2$, GN prior $\lambda_u{=}0.25$ (\cref{app:droid}) \\
\bottomrule
\end{tabularx}
\end{table}

\subsection{Timing protocol and compute}
\label{app:timing-protocol}

\paragraph{Unit convention and amortisation.}
All latencies in \cref{fig:pareto-timing,fig:timing-breakdown} and \cref{tab:rate-matched-cem,tab:frontier-cem} report milliseconds per physical frame (five frames per model step) at batch size 1 on an NVIDIA A40 GPU after warm-up, with CUDA synchronisation and excluding simulator rendering. Periodic planners and action-chunk policies are amortised over their execution cadence; for our controller, path redraws are amortised over the empirical redraw cadence, while buffered frames within each five-frame block execute without invoking the controller.

\paragraph{Matched frontier-CEM latency.}
On matched non-redraw control steps at batch size 1, our Gauss--Newton controller averages 30.5\,ms/frame versus 78.3\,ms/frame for frontier CEM ($2.56\times$ faster per update, and $2.2\times$ faster including amortised path redraws at 35.2\,ms/frame).

\paragraph{Compute summary.}
One 25-path, 50-step DDIM redraw at $P = 200$ costs roughly 12.5\,TFLOP and is amortised over many control steps (at most 11 calls per episode). Training each 200\,000-step path prior took $\approx 8.7$\,h on a single V100-32GB GPU (\cref{tab:planner}).

\section{Notation and units}
\label{app:notation}

\Cref{tab:notation} collects the symbols, dimensions, and conventions used in the implementation and theoretical analysis below.

\begin{table}[!htbp]
\centering
\caption{Main symbols, dimensions, and conventions.}
\label{tab:notation}
\scriptsize
\setlength{\tabcolsep}{2.5pt}
\begin{tabular}{@{}ll@{\hspace{6pt}}ll@{}}
\toprule
Symbol & Meaning & Symbol & Meaning \\
\midrule
$\phi$, $f$ & encoder, predictor & $\mu^{(k)}$, $\mu$ & $\mu^{(k)} \in \R^{P \times n}$, $\mu \in \R^{\tau n}$ (window) \\
$z_t$, $u_t$ & latent state ($\R^n$), action ($\R^m$) & $K$, $P$ & paths per call, waypoints (incl.\ ends) \\
$n$, $m$ & latent ($192$), packed action dim. & $s_i$, $\ell_i$, $\zeta_y$ & $i/(P{-}1)$, line point, deviation scale \\
$H$ & goal offset (physical env.\ steps) & $\mathcal{L}_j$, $\bar a$ & total raw arc length of path $j$; raw arc coord. \\
$\tau$, $E$ & window length, executed steps & $p_j$, $p^*$, $a$ & frac.\ index, clipped end, norm.\ arc \\
$\bar U$, $\bar Z$ & nominal actions, nominal rollout & $r_{\mathrm{cov}}$, $\sigma_0^2$ & covariance rank, variance floor \\
$\delta U$, $w$ & action change ($\R^{\tau m}$) & $Q_k$, $D_{j,i}$, $G_{j,i}$ & precision, residual diag., factor \\
$M$, $M_\tau$, $\mathcal{H}$ & Jacobian, last block, $M^\T Q M$ & $A = \Phi S \Psi^\T$ & $Q^{1/2}M$, SVD, $r_A = \operatorname{rank} A$ \\
$\Delta$, $d$ & gap $\mu - \bar Z$, whitened $Q^{1/2}\Delta$ & $\xi$, $w_{\mathrm{unc}}$ & $\Phi^\T d$, unconstrained step $A^+ d$ \\
$R$, $\ell$, $\lambda$ & action precision, TR multipliers & $\efree$, $\ered$ & squared free, reducible residuals \\
$b$, $N$, $\varepsilon_{\mathrm{fd}}$ & step budget, GN iters, FD step & $\rho$, $\vartheta$, $\bar a_{\mathrm{coast}}$ & tangent reach, unit tangent, coast \\
$\hat d$, $\alpha_{\mathrm{EMA}}$, $z_{\mathrm{pred}}$ & drift, EMA rate, linearised pred. & $\chi^2_{r_A}(p_\chi)$, $\nu_{\mathrm{dof}}$ & reach tol.\ ($p_\chi{=}0.99$), $\tau n - r_A$ \\
$T_s$, $\delta$, $\gamma_r$ & stall win., thresh., surprise tol. & $c_j$, $\kappa_c$, $h$ & hold free res., scale, reach hyst. \\
$T_d$, $\eta$ & diffusion steps ($50$), DDIM $\eta$ & $C_{\mathrm{tot}}$, $C_{\mathrm{free}}$ & envelope total, free residuals \\
\bottomrule
\end{tabular}
\end{table}

\paragraph{Units and worked example.}
One world-model action $u_t \in \R^m$ packs five physical simulator actions ($m = 10$ on TwoRoom, Reacher, and PushT; $m = 25$ on Cube). A goal offset $H$ spans $H$ physical steps ($H + 1$ recorded frames), and each standard episode runs for at most $2H$ physical steps. On PushT ($H = 200$), the controller predicts $\tau = 5$ model steps (25 physical frames) with step budget $b = 0.5\sqrt{50}$ ($b/3$ per Gauss--Newton iteration) and executes $E = 1$ model step (five frames) before observing again, allowing at most $2H/5 = 80$ control decisions per episode. Throughout, $\norm{v}_Q^2 = v^\T Q v$.

\section{Implementation details}
\label{app:implementation}

This section describes the path prior and controller as implemented. Compared with the overview in \cref{sec:method}, two details are specialised for speed and simplicity: tracking precision is computed per waypoint (block-diagonal across time; \cref{app:planset}), and route selection compares paths on a shared progress grid (\cref{app:frontier}). All hyperparameter values are collected in \cref{tab:controller-settings,tab:planner}.

\subsection{The path prior: architecture and training}
\label{app:planner}

All four primary $\Sigma$-LeWM path priors share the same diffusion transformer architecture and training schedule (\cref{tab:planner}).

\paragraph{Data, normalisation, and batching.}
Every training frame is encoded once with the frozen world-model encoder and z-scored per latent dimension using training-set statistics (holding out 2\% of episodes for validation). As in \eqref{eq:bridge}, a path of $P$ waypoints is represented by its normalised deviation $y_i$ from the straight chord $\ell_i = z_0 + s_i (z_g - z_0)$ with $s_i = i/(P - 1)$, scaled by the training-set RMS deviation $\zeta_y$ and pinned at the endpoints ($y_0 = y_{P-1} = 0$).

To make paths duration-free, 75\% of batches sample random sub-segments with random waypoint counts $P$ and frame strides, while 25\% sample whole episodes with random strides. The model sees the waypoint count $P$ but never the frame stride between waypoints, leaving traversal speed to the online reach frontier.

\paragraph{Network and diffusion objective.}
Each waypoint token embeds the noisy deviation $y^{(t)}_i$, the straight-line point $\ell_i$, and sinusoidal features of $s_i$. Global conditioning combines the endpoints $[z_0, z_g, z_g - z_0]$ with the diffusion step $t$ and waypoint count $P$ via adaLN-zero across six DiT-style transformer blocks~\cite{dit} using rotary position embeddings~\cite{rope} and SwiGLU MLPs~\cite{swiglu}. The output head is zero-initialised (so the untrained model predicts the straight chord) and masked at the endpoints.

We use a standard cosine noise schedule~\cite{iddpm} with $T_d = 50$ steps, adding Gaussian noise only to the $P^\star = P - 2$ interior waypoints and minimising the clean-deviation MSE:
\begin{equation}
  \mathcal L(\theta) = \E_{Z, t, \varepsilon}\Big[ \tfrac{1}{P^\star n} \textstyle\sum_{i=1}^{P^\star} \big\lVert \hat y_{\theta,i}(y^{(t)}, t, z_0, z_g) - y_i \big\rVert^2 \Big].
  \label{eq:planner-loss}
\end{equation}
At test time, we draw paths with 50 deterministic DDIM steps~\cite{ddim} ($\eta = 0$), keeping endpoints masked after each step, and select the lowest-validation-loss EMA checkpoint (\cref{tab:planner}).

\begin{table}[tbp]
\centering
\caption{Path-prior architecture and training configuration on non-reserved demonstration episodes.}
\label{tab:planner}
\scriptsize
\setlength{\tabcolsep}{2.5pt}
\begin{tabular}{@{}lllll@{}}
\toprule
 & TwoRoom & Reacher & PushT & Cube \\
\midrule
\multicolumn{5}{@{}l}{\textit{Data (frozen $\Sigma$-LeWM encoder, $n = 192$, 2\% episode validation split)}} \\
train / val episodes & 9\,414 / 192 & 9\,364 / 191 & 17\,623 / 360 & 9\,442 / 193 \\
train frames & 0.87\,M & 1.88\,M & 2.18\,M & 1.90\,M \\
episode length (frames) & 31--101 & 201 & 49--246 & 201 \\
deviation scale $\zeta_y$ & 1.004 & 1.029 & 1.009 & 1.032 \\
\midrule
\multicolumn{5}{@{}l}{\textit{Batching and architecture}} \\
batch size & \multicolumn{4}{p{0.68\textwidth}}{128 trajectories with a common waypoint count $P$} \\
sampling mix & \multicolumn{4}{p{0.68\textwidth}}{75\% segments ($P \in [16, 101/128]$), 25\% whole episodes; frame stride $\le 10$} \\
transformer & \multicolumn{4}{p{0.68\textwidth}}{6 DiT blocks, width 512, 8 heads, SwiGLU 2048, RoPE, dropout 0.05 (37.3\,M params)} \\
\midrule
\multicolumn{5}{@{}l}{\textit{Diffusion and optimisation}} \\
diffusion & \multicolumn{4}{p{0.68\textwidth}}{cosine schedule ($T_d = 50$), $x_0$-prediction MSE, deterministic DDIM ($\eta = 0$)} \\
optimiser & \multicolumn{4}{p{0.68\textwidth}}{AdamW~\cite{adamw}, lr $2{\times}10^{-4}$ (1k warm-up, cosine decay to $2{\times}10^{-5}$), 200k steps} \\
EMA & \multicolumn{4}{p{0.68\textwidth}}{decay 0.999; lowest validation-loss checkpoint} \\
\bottomrule
\end{tabular}
\end{table}

\subsection{Plan set: alignment and per-waypoint precision}
\label{app:planset}

After sampling $K$ paths $\{\mu^{(k)}\}_{k=1}^K \subset \R^{P \times n}$ from the path prior, the controller aligns them to a common progress index and estimates a local tracking precision at each waypoint.

\paragraph{Medoid and monotone alignment.}
We project all $K$ paths into their top-8 principal subspace and pick the medoid (the path with smallest summed pairwise distance to the rest). After resampling the medoid uniformly in projected arc length, we monotonically align each path to it within a forward-only window of $0.25P$ indices, keeping the start and goal endpoints pinned.

\paragraph{Per-waypoint precision.}
Rather than a dense cross-time covariance over all $\tau$ steps, the controller computes a separate precision matrix $Q_{j,i} \in \R^{n \times n}$ for each path $j$ and waypoint $i$, making the window precision $Q$ block-diagonal across time. Let $\Delta_{k,j,i} = \mu^{(k)}_i - \mu^{(j)}_i$ be the difference to neighbour path $k$, and let $v_{j,i} \in \R^n$ be the elementwise mean squared difference across the other $K - 1$ draws.
\begin{itemize}
  \item \emph{Diagonal mode ($r_{\mathrm{cov}} = 0$, TwoRoom and Reacher):} $Q_{j,i} = \diag(\max(v_{j,i}, \sigma_0^2))^{-1}$, matching \eqref{eq:precision}.
  \item \emph{Low-rank plus diagonal mode ($r_{\mathrm{cov}} > 0$, PushT and Cube):} We extract the top $r_{\mathrm{eff}} = \min(r_{\mathrm{cov}}, K - 1)$ eigenpairs $\{(\kappa_l, e_l)\}$ of the neighbour second-moment matrix around path $j$, giving factors $g_l = \sqrt{\kappa_l}\,e_l$ collected into $G_{j,i}$. Subtracting the retained low-rank diagonal gives the floored residual diagonal $D_{j,i} = \max\big(v_{j,i} - \sum_l g_l \odot g_l,\, \sigma_0^2\big)$, so variance is not double-counted. On Cube, we use $\Sigma_{j,i} = \diag(D_{j,i}) + G_{j,i}G_{j,i}^\T$ directly; on PushT, we additionally deflate each retained eigenvalue by $e_l^\T \diag(D_{j,i}) e_l$ (clamped at zero) so variance along $e_l$ matches $\max(\kappa_l, e_l^\T \diag(D_{j,i}) e_l)$.
\end{itemize}
To evaluate covariance between waypoints $i$ and $i + 1$ at fraction $f \in [0, 1]$, we interpolate linearly: $\Sigma(f) = (1 - f)\Sigma_i + f\Sigma_{i+1}$, giving $D(f) = (1 - f)D_i + f D_{i+1}$ and $G(f) = [\sqrt{1 - f}\,G_i,\; \sqrt{f}\,G_{i+1}]$ without sign-flip ambiguities. Inverting $\Sigma = \diag(D) + G G^\T$ via the Woodbury identity yields
\begin{equation*}
  Q = W_d - C C^\T, \qquad W_d = \diag(D)^{-1}, \qquad C = W_d\, G\, L^{-\T}, \qquad L L^\T = I + G^\T W_d G,
\end{equation*}
which remains well-defined even where spread vanishes at the pinned endpoints.

\subsection{Window Jacobian and bounded tracking step}
\label{app:controller}

\subsubsection{Window Jacobian}
\label{app:jacobian}

To linearise the $\tau$-step world-model rollout around the nominal actions $\bar U$, we estimate the window Jacobian $M = \partial Z / \partial U \in \R^{\tau n \times \tau m}$ via central finite differences in standardised action units ($\varepsilon_{\mathrm{fd}} = 0.01$):
\begin{equation*}
  M_{:, k} = \frac{Z(\bar U + \varepsilon_{\mathrm{fd}} e_k) - Z(\bar U - \varepsilon_{\mathrm{fd}} e_k)}{2\varepsilon_{\mathrm{fd}}}, \qquad k = 1, \dots, \tau m.
\end{equation*}
Because the rollout is causal, perturbing an action at step $t$ only affects future states from step $t + 1$ onward; upper-block-triangular entries are zero, so causal batching skips 40\% of perturbed predictor-step evaluations at $\tau = 5$.

\subsubsection{Bounded tracking step}
\label{app:solver}

At each of the $N = 3$ Gauss--Newton iterations, the controller solves the trust-region subproblem
\begin{equation*}
  \min_{\norm{\delta U} \le b/N} \tfrac{1}{2}\norm{\bar Z + M\delta U - \mu}_Q^2.
\end{equation*}
Let $\mathcal{H} = M^\T Q M$ and $g = M^\T Q(\mu - \bar Z)$. If the unconstrained minimum-norm step $\delta U = \mathcal{H}^+ g$ lies inside the trust ball $\norm{\delta U} \le b/N$, we take it directly. Otherwise, we find the unique multiplier $\ell > 0$ satisfying $\norm{(\mathcal{H} + \ell I)^{-1} g} = b/N$~\cite{more1983trust} in the eigenbasis of $\mathcal{H}$ using safeguarded Newton steps with a bisection fallback (keeping the small Woodbury and basis solves in double precision). After each update, standardised actions are clipped to $|u| \le 4$.

\subsection{Progress, reach frontier, and route selection}
\label{app:frontier}

\paragraph{Progress estimation.}
After encoding each new observation $z_t = \phi(o_t)$, the controller updates the current fractional index $p_j \in [0, P - 1]$ on every path $j$ by projecting $z_t$ onto the forward segment $[p_j,\, \min(p_j + 0.25P,\, P - 1)]$ in raw latent space. Because the paths are aligned to the arc-length-resampled medoid, $p_j/(P-1)$ is the normalised arc length $a$ of~\cref{sec:reach}.

\paragraph{Fine reach frontier.}
On the active path $j^*$ (with total arc length $\mathcal{L}_{j^*}$), we first find the closest point ahead of current progress $p_{j^*}$ to the end of the nominal rollout $\bar z_\tau$, and take the unit path tangent $\vartheta$ there. Under step budget $b$, the maximum first-order displacement along $\vartheta$ is
\begin{equation*}
  \rho = \max_{\norm{w} \le b} \vartheta^\T M_\tau w = b\norm{M_\tau^\T \vartheta},
\end{equation*}
where $M_\tau$ is the last block row of $M$. We place 48 candidate endpoints uniformly in arc length from current progress up to $\max(\mathcal{L}_{j^*},\, \bar a_{\mathrm{coast}} + \rho)$ (plus the hold candidate at current progress). For each candidate, $\tau$ target anchors are spaced evenly along the path and clamped at the goal. We evaluate each candidate's reducible residual $\ered = e - \efree$ and select the furthest candidate satisfying $\ered \le \min_{q'} \ered(q') + \chi^2_{r_A}(0.99)$, where $r_A$ is the numerical rank of $M$.

\paragraph{Route selection.}
At the first Gauss--Newton iteration of each control step, the controller compares all $K$ paths on a shared progress grid:
\begin{enumerate}
  \item Compute each path's tangent reach bound clipped at the goal, $\min(\bar a_{\mathrm{coast},j} + \rho_j, \mathcal{L}_j)$, ahead of the incumbent's current index $p_{\mathrm{inc}}$ and form a shared 16-point index grid $p_q$ spanning the farthest reach across all $K$ paths.
  \item For each path $j$ and grid point $q$, interpolate the $\tau$-step target window and compute its budgeted total cost $C_{\mathrm{tot}}[j, q]$ and free residual $C_{\mathrm{free}}[j, q]$ under the environment's selection metric (\cref{tab:controller-settings}).
  \item Take the best path at each grid point, $j(q) = \argmin_j C_{\mathrm{tot}}[j, q]$, with reducible residual $\ered(q) = C_{\mathrm{tot}}[j(q), q] - C_{\mathrm{free}}[j(q), q]$. Pick the furthest grid point $q^*$ satisfying $\ered(q^*) \le \min_{q'} \ered(q') + \chi^2_{r_A}(0.99)$, proposing $j_{\mathrm{new}} = j(q^*)$.
  \item Keep the incumbent path $j_{\mathrm{prev}}$ unless $j_{\mathrm{new}}$ beats it by strictly more than the hysteresis margin $2\kappa_c$ in total cost at $q^*$.
\end{enumerate}
Note that this shared-grid envelope selector differs slightly from the conceptual per-route rule \eqref{eq:select} analysed in \cref{app:rules}. Once $j^*$ is chosen, the fine reach frontier is recomputed on path $j^*$ at every Gauss--Newton iteration.

\paragraph{Zero-reducible stretches.}
Because the reach test checks only $\ered$, a stretch whose gap is entirely orthogonal to the action space has $\ered = 0$ and passes at any distance. In practice, route selection penalises free error through total cost $C_{\mathrm{tot}}$, and persistent lack of progress triggers a replan. Adding an explicit gate on $\efree$ is a natural extension we did not explore here.

\subsection{Closing the loop and full algorithm}
\label{app:loop}

\paragraph{Model-error drift.}
At each step we compare the observed latent $z_t$ to the previous linearised prediction $z_{\mathrm{pred}}$ and update an exponential moving average of one-step drift, $\hat d \leftarrow (1 - \alpha_{\mathrm{EMA}})\hat d + \alpha_{\mathrm{EMA}} (z_t - z_{\mathrm{pred}})/E$ ($\alpha_{\mathrm{EMA}} = 0.5$). Route selection shifts the nominal rollout by $k\hat d$ at step $k$; the fine reach frontier and Gauss--Newton step use the unshifted rollout.

\paragraph{Stall and surprise replanning.}
The controller triggers a fresh batch of $K$ paths from $z_t$ to $z_g$ whenever either (i) the ranges of progress $p_{j^*}$ and target $p^*$ over the last $T_s = 3$ solves are both below $\delta = 0.1$ waypoints (stall, subject to a 2-solve cooldown after a redraw), or (ii) the one-step prediction error exceeds $\norm{z_t - z_{\mathrm{pred}}}_2 > \gamma_r$ (surprise, eligible after 1 solve before the first redraw and after a 3-solve cooldown thereafter). Both triggers share a cap of 10 redraws per episode (\cref{tab:controller-settings}); redrawing resets paths and progress while keeping the nominal actions $\bar U$ and drift estimate $\hat d$.

\paragraph{Warm start, execution, and DROID overrides.}
Nominal actions $\bar U$ are initialised with small zero-mean Gaussian noise ($\sigma = 10^{-3}$). After $N = 3$ Gauss--Newton iterations, we execute the first $E = 1$ model step (five physical frames, stopping immediately on success), shift $\bar U$ forward by $E$, and fill the vacated tail with fresh small noise. \Cref{alg:loop} summarises the four-environment loop. On DROID (\cref{app:droid}), the controller keeps the same Gauss--Newton structure with 5\,Hz adaptations: index-spaced reach candidates (using effective spectral rank, $p_\chi = 0.99$, and cached reference/precision across iterations), a backtracking trust region with Gaussian action prior ($\lambda_u = 0.25$), diagonal-Mahalanobis route switching at current progress, drift off, and stall plus surprise replanning from the current state $z_t$ with latched goal-hold near completion.

\begin{algorithm}[!htbp]
\caption{One episode of the planner--controller loop (four-environment suite).}
\label{alg:loop}
\begin{algorithmic}[1]
\Require frozen world model $(\phi, f)$, path prior, observations $(o_0, o_g)$, settings (\cref{tab:controller-settings})
\State Encode $z_0 \gets \phi(o_0)$, $z_g \gets \phi(o_g)$; sample $K$ paths, align to medoid, build precisions (\cref{app:planset})
\State Initialise $j^* \gets \text{medoid}$, $p_j \gets 0$, $\hat d \gets 0$, $z_{\mathrm{pred}} \gets z_0$, redraws $\gets 0$, $\bar U \sim \mathcal N(0, 10^{-6}I)$
\For{control step $t = 0, 1, \dots$ until success or budget $2H$}
  \State Encode $z_t \gets \phi(o_t)$ and compute prediction residual $r_t \gets z_t - z_{\mathrm{pred}}$
  \If{(stall flagged \textbf{or} $\norm{r_t}_2 > \gamma_r$ past cooldown) \textbf{and} redraws $< 10$}
    \State Resample $K$ paths from $z_t$ to $z_g$, align, rebuild precisions; reset $j^*$, $p_j$, and stall buffers
  \EndIf
  \State Update drift $\hat d \gets (1 - \alpha_{\mathrm{EMA}})\hat d + \alpha_{\mathrm{EMA}}\, r_t / E$ and forward-project progress $p_j$ on all paths
  \For{Gauss--Newton iteration $i = 1, \dots, N$}
    \State Roll out $\bar U$ from $z_t$ to get nominal states $\bar Z$ and window Jacobian $M$ (\cref{app:jacobian})
    \If{$i = 1$}
      \State Select route $j^*$ on the shared 16-point grid using drift-shifted $\bar Z + [k\hat d]$ (\cref{app:frontier})
    \EndIf
    \State Select fine frontier target window $\mu$ (and precision $Q_{j^*}$) on path $j^*$ using unshifted $\bar Z$
    \State Solve trust-region step $\norm{\delta U} \le b/N$ (\cref{app:solver}) and update $\bar U \gets \operatorname{clip}(\bar U + \delta U, -4, 4)$
  \EndFor
  \State Store linearised prediction $z_{\mathrm{pred}}$ at step $E$ and update stall buffer with $(p_{j^*}, p^*)$
  \State Execute first $E$ model step (checking physical success each frame); shift $\bar U$ forward for next step
\EndFor
\end{algorithmic}
\end{algorithm}

\section{Theoretical analysis under the local model}
\label{app:theory}

This section analyses the linear-quadratic tracking subproblem, its relation to search and learned action heads, and the local properties of the budgeted residual and reach test. All results apply to a fixed local linearisation and fixed precision; they explain the structure of the controller rather than certifying nonlinear physical reachability.

\subsection{Goal reaching as inference under a linear-quadratic approximation}
\label{app:gibbs}

The path prior defines a distribution over full $P$-point paths in $\R^{Pn}$, not directly over $\tau$-step rollouts. Conditioned on the nominal rollout $\bar Z$, a candidate target window $\mu \in \R^{\tau n}$, and its precision $Q \succeq 0$, the controller forms a local quadratic cost over action changes $\delta U \in \R^{\tau m}$. With gap $\Delta = \mu - \bar Z$, window Jacobian $M$ from \eqref{eq:ltv}, and a Gaussian action-prior precision $R \succ 0$, define
\begin{equation*}
  J(\delta U) = \tfrac{1}{2}\norm{\Delta - M\delta U}_Q^2 + \tfrac{1}{2}\,\delta U^\T R\,\delta U, \qquad \mathcal{H}_R = M^\T Q M + R.
\end{equation*}
Under this local surrogate, \eqref{eq:posterior} becomes the Gaussian posterior
\begin{equation}
  p(\delta U \mid \mu) \;\propto\; \exp\!\big(-\tfrac{1}{2}\norm{\Delta - M\delta U}_Q^2\big)\,\exp\!\big(-\tfrac{1}{2}\,\delta U^\T R\,\delta U\big) = e^{-J(\delta U)}.
  \label{eq:gibbs}
\end{equation}
In the trust-region solver of \cref{app:solver}, the multiplier $\ell$ plays a role analogous to $R$, except that $\ell$ may vanish when the step stays inside the budget ball.

\subsubsection{Action distribution and orthogonal split}
\label{app:posterior}

Completing the square around $\delta U^* = \mathcal{H}_R^{-1} M^\T Q \Delta$ gives
\begin{equation}
  J(\delta U) = \tfrac{1}{2}(\delta U - \delta U^*)^\T \mathcal{H}_R\,(\delta U - \delta U^*) + J^*, \qquad
  J^* = \tfrac{1}{2}\,\Delta^\T \big(Q - Q M \mathcal{H}_R^{-1} M^\T Q\big)\,\Delta.
  \label{eq:complete}
\end{equation}
Hence $e^{-\beta J} \propto \mathcal N(\delta U^*,\, (\beta\mathcal{H}_R)^{-1})$; at $\beta = 1$ this is \eqref{eq:gibbs}, whose mean minimises \eqref{eq:track}. When $Q$ is invertible, the Woodbury identity rewrites the minimum cost as $J^* = \tfrac{1}{2}\Delta^\T (Q^{-1} + M R^{-1} M^\T)^{-1}\Delta$, half the squared Mahalanobis distance of $\Delta$ under the predictive covariance $Q^{-1} + M R^{-1} M^\T$.

With $\tilde M = Q^{1/2}M$ and isotropic regularisation $R = \varepsilon_r I$, taking $\varepsilon_r \downarrow 0$ gives $\mathcal{H}_R^{-1} M^\T Q \to \tilde M^+ Q^{1/2}$, the $Q$-weighted minimum-norm least-squares step. Writing $\Delta = M\delta U^\circ + e$ with $M^\T Q e = 0$ eliminates the cross term:
\begin{equation}
  J(\delta U) = \tfrac{1}{2}\norm{M(\delta U - \delta U^\circ)}_Q^2 + \tfrac{1}{2}\,\delta U^\T R\,\delta U + \tfrac{1}{2}\norm{e}_Q^2.
  \label{eq:split-app}
\end{equation}
The optimal step $\delta U^*$ therefore depends only on the reachable part $M\delta U^\circ$, while the unreachable component contributes the constant $\tfrac{1}{2}\norm{e}_Q^2 = \tfrac{1}{2}\efree$. Replacing the Gaussian prior on $\delta U$ with a uniform prior on the ball $\norm{\delta U} \le b$ yields the budgeted formulation analysed in \cref{app:route}.

\subsection{Inverting a window against a single transition}
\label{app:window}

\paragraph{Single step vs.\ multi-step window.}
For $\tau = 1$, $M = B_t$ and \eqref{eq:track} reduces to $\delta u_t = (B_t^\T Q B_t + R)^{-1} B_t^\T Q(\mu_{t+1} - \bar z_{t+1})$, which approaches the pseudoinverse step $B_t^+(\mu_{t+1} - \bar z_{t+1})$ as $R = \varepsilon_r I \to 0$ with $Q = I$---the local linear analogue of a one-step inverse dynamics model.

Over a $\tau$-step window under a first-order Markov linearisation $z_{t+1} = f(z_t, u_t)$, action $u_t$ propagates to later states through the column block $M_{:,t} = [0; \dots; B_t; F_{t+1}B_t; \dots; \Gamma(\tau, t+1) B_t]$, where $\Gamma(k, t+1) = F_{k-1}\cdots F_{t+1}$ and $\Gamma(t+1, t+1) = I$. Because the implemented precision is block-diagonal across time with positive-definite blocks $Q_k$ (\cref{app:planset}),
\begin{equation*}
  M_{:,t}^\T Q M_{:,t} = B_t^\T Q_{t+1} B_t + \textstyle\sum_{k > t+1} B_t^\T \Gamma(k, t+1)^\T Q_k\, \Gamma(k, t+1) B_t \;\succeq\; B_t^\T Q_{t+1} B_t.
\end{equation*}
By Weyl's monotonicity inequality~\cite{hornjohnson}, every eigenvalue of this diagonal Gram block is at least the corresponding single-step eigenvalue: looking ahead cannot reduce directional sensitivity in this block, although the condition number can still change and all $\tau$ actions are coupled when optimised jointly.

\paragraph{Null space, multi-step heads, and process noise.}
Under the same Markov linearisation with $Q_{t+1} \succ 0$, $B_t v = 0$ implies $\Gamma(k, t+1) B_t v = 0$ for all $k > t$, so $\operatorname{null}(M_{:,t}) = \operatorname{null}(B_t)$; along those flat directions, an isotropic prior selects zero change. (In practice, the $\Sigma$-LeWM predictor also uses short rollout history, so this Markov identity is an idealisation.)

Unlike our controller, which finds one action sequence predicted to track the window, a learned multi-step regression head such as IDM-w estimates the conditional mean over dataset action windows reaching a lookahead state. When distinct contact modes reach the same state, their average need not be feasible, which is one plausible reason IDM-w trails IDM-1 in \cref{tab:controller-comparison}.

Finally, under independent additive Gaussian process noise $z_{t+1} = f(z_t, u_t) + \xi^{\mathrm{proc}}_t$ with $\xi^{\mathrm{proc}}_t \sim \mathcal N(0, W_t)$ and $W = \operatorname{blkdiag}(W_t)$, the linearised rollout is $Z = \bar Z + M\delta U + N_\xi \xi^{\mathrm{proc}}$. For invertible $Q \succ 0$, marginalising $\xi^{\mathrm{proc}}$ replaces $Q$ by $(Q^{-1} + N_\xi W N_\xi^\T)^{-1}$, downweighting later steps where propagated noise accumulates. We leave stochastic extensions to future work.

\subsection{Relation to search-based planners and learned action heads}
\label{app:search}

\paragraph{MPPI and sampling cost.}
MPPI~\cite{mppi} samples $\delta U^{(i)} \sim \mathcal N(0, \Sigma_\epsilon)$ ($i = 1, \dots, S$) and updates $\bar U \leftarrow \bar U + \sum_i \omega_i \delta U^{(i)}$ with weights $\omega_i \propto e^{-C_i/\nu}$ ($\nu > 0$). This estimates the mean of $q^*(\delta U) \propto \mathcal N(\delta U; 0, \Sigma_\epsilon)e^{-C(\delta U)/\nu}$ by self-normalised importance sampling. For a terminal quadratic cost $C(\delta U) = \tfrac{1}{2}\norm{z_g - z_\tau}_{Q_\tau}^2$ under $z_\tau \approx \bar z_\tau + M_\tau \delta U$, $q^*$ is Gaussian with mean
\begin{equation}
  \E_{q^*}[\delta U] = \big(M_\tau^\T Q_\tau M_\tau + \nu \Sigma_\epsilon^{-1}\big)^{-1} M_\tau^\T Q_\tau (z_g - \bar z_\tau).
  \label{eq:mppi-mean}
\end{equation}
Setting $Q = \operatorname{blkdiag}(0, \dots, 0, Q_\tau)$, $R = \nu \Sigma_\epsilon^{-1}$, and $\beta = 1/\nu$ matches $e^{-\beta J}$ in \eqref{eq:complete} in the unconstrained, single-linearisation case.

To see why importance sampling struggles in tightly constrained directions, take the favourable case where the proposal is already centred at the optimum. With $v = \Sigma_\epsilon^{-1/2}\delta U \sim \mathcal N(0, I)$, the unnormalised weights are $\tilde\omega = e^{-\frac{1}{2}v^\T \Omega v}$, where $\Omega = \Sigma_\epsilon^{1/2} M_\tau^\T Q_\tau M_\tau \Sigma_\epsilon^{1/2}/\nu$ has eigenvalues $\{\varpi_l\}$. Using $\E[e^{-\frac{t}{2} v^\T \Omega v}] = \det(I + t\Omega)^{-1/2}$ for $t = 1, 2$, the large-$S$ effective sample size is
\begin{equation}
  S_{\mathrm{eff}} \approx S\,\frac{\E[\tilde\omega]^2}{\E[\tilde\omega^2]} = S \prod_l \frac{\sqrt{1 + 2\varpi_l}}{1 + \varpi_l}.
  \label{eq:ess}
\end{equation}
Each stiff direction ($\varpi_l \gg 1$) shrinks the effective sample size by roughly $\sqrt{2 / \varpi_l}$. This is an asymptotic illustration for a fixed Gaussian proposal on a quadratic objective rather than a finite-sample bound for CEM or nonlinear rollouts.

\paragraph{CEM and search baselines.}
CEM refits its proposal to top-scoring elites to approximate an unregularised optimum. In \cref{tab:main-results}, the search baselines differ in both target and search space: direct CEM shoots towards $z_g$, $\Sigma$-IDWM searches over diffusion noise for subgoals, AP-rank/AP-CEM score or refine retrieved dataset chunks, and SAGE/H-JEPA plan over learned subgoals. When CEM is instead guided by our reach-frontier targets (\cref{tab:controller-comparison,tab:frontier-cem}), it closes most of the gap on three tasks but still falls behind Gauss--Newton on Cube.

\subsubsection{Learned action heads}
\label{app:learned}

Under squared error $\min_\theta \E_{\mathcal D}\norm{\hat u_\theta(z_t, z_{\mathrm{tgt}}) - u}^2$, the population minimiser is the conditional mean
\begin{equation*}
  \E_{\mathcal D}[u \mid z_t, z_{\mathrm{tgt}}] = \int u\,\frac{\pi_{\mathcal D}(u \mid z_t)\, p_{\mathcal D}(z_{\mathrm{tgt}} \mid z_t, u)}{p_{\mathcal D}(z_{\mathrm{tgt}} \mid z_t)}\,du.
\end{equation*}
Here $z_{\mathrm{tgt}}$ is a nearby frame for IDM-1, a lookahead waypoint for IDM-w, and the goal $z_g$ for P-D (\cref{app:closest}). Compared with \eqref{eq:gibbs}, the action prior is replaced by the dataset behaviour distribution $\pi_{\mathcal D}$ and the world model by empirical transitions, so squared-error heads average over ambiguous modes and are undefined off dataset support.

Diffusion-based GCBC~\cite{diffusionpolicy} avoids mode averaging within dataset support by modelling $p_{\mathcal D}(u \mid z_t, z_g)$ directly. HIQL~\cite{hiql} uses advantage-weighted regression, targeting $\pi(u \mid z, w_{\mathrm{sg}}) \propto \pi_{\mathcal D}(u \mid z)\exp(\beta_{\mathrm{AWR}} A(z, u, w_{\mathrm{sg}}))$ with a learned dataset advantage $A$ in place of online world-model tracking.

\subsection{Budgeted residual, evidence, and zero-temperature limit}
\label{app:route}

Here we derive the free/reducible residual split \eqref{eq:residuals} and connect it to a tempered model over a fixed path $j$ and stretch $a \in [0, 1]$. Fix $(j, a)$ with positive-definite precision $Q_j(a)$, whitened map $A_j(a) = Q_j(a)^{1/2}M \in \R^{\tau n \times \tau m}$, and whitened gap $d_j(a) = Q_j(a)^{1/2}(\mu^{(j)}(a) - \bar Z)$. While $Q_j(a)$ and $A_j(a)$ vary with $a$ via anchor interpolation, $r_A = \operatorname{rank} A_j(a) = \operatorname{rank} M$ is constant for $Q_j(a) \succ 0$. Omitting $(j, a)$ where clear, write the compact SVD
\begin{equation}
  A = \Phi S \Psi^\T, \qquad \Phi^\T \Phi = I_{r_A}, \quad \Psi^\T \Psi = I_{r_A}, \quad S = \diag(\sigma_1, \dots, \sigma_{r_A}) \succ 0.
  \label{eq:svd-app}
\end{equation}
Assume first full column rank ($r_A = \tau m$), so $\Psi$ is orthogonal and $v = \Psi^\T w$ preserves norms ($\norm{v} = \norm{w}$).

\paragraph{Tempered score and orthogonal split.}
Replacing the Gaussian prior in \cref{app:gibbs} with a uniform prior on the budget ball $\mathcal W_b = \{w \in \R^{\tau m} : \norm{w} \le b\}$ ($b > 0$), uniform path weights $\pi_j = 1/K$, and inverse temperature $\beta > 0$, define
\begin{equation}
  p_\beta(j, w) \;\propto\; \pi_j\, e^{-\frac{\beta}{2}\norm{A_j w - d_j}^2}\,\mathbf{1}[\norm{w} \le b].
  \label{eq:joint}
\end{equation}
(We omit $(\det Q_j)^{1/2}$ so narrower precision does not artificially inflate a route's score.) With $\Pi = \Phi\Phi^\T$, Pythagorean orthogonality splits the squared residual into reachable and free parts:
\begin{equation}
  \norm{Aw - d_j}^2 = \norm{\Pi(Aw - d_j)}^2 + \norm{(I - \Pi)(Aw - d_j)}^2 = \norm{S\Psi^\T w - \xi_j}^2 + e_{\mathrm{free},j},
  \label{eq:split}
\end{equation}
where $\xi_j = \Phi^\T d_j$ and $e_{\mathrm{free},j} = \norm{(I - \Phi\Phi^\T)d_j}^2 = \min_w \norm{Aw - d_j}^2$.

\paragraph{Budgeted conditional and path evidence.}
Given path $j$, the constant factor $e^{-\frac{\beta}{2}e_{\mathrm{free},j}}$ cancels, leaving a truncated Gaussian:
\begin{equation}
  p_\beta(w \mid j) \;\propto\; e^{-\frac{\beta}{2}\norm{S\Psi^\T w - \xi_j}^2}\,\mathbf{1}[\norm{w} \le b] \;\propto\; \mathcal N\big(w;\, w_{\mathrm{unc},j},\, (\beta A^\T A)^{-1}\big)\,\mathbf{1}[\norm{w} \le b],
  \label{eq:one-path}
\end{equation}
centred at the unconstrained step $w_{\mathrm{unc},j} = \Psi S^{-1}\xi_j = A^+ d_j$ with covariance $(\beta A^\T A)^{-1}$. In rotated coordinates $v = \Psi^\T w$, the mode inside $\norm{v} \le b$ is the trust-region solution $w = \Psi v(\lambda)$ in \eqref{eq:secular} below.

Integrating out $w$ gives path posterior $P_\beta(j) \propto \pi_j E_j(\beta)$ with evidence
\begin{equation}
  E_j(\beta) = \int_{\R^{\tau m}} e^{-\frac{\beta}{2}\norm{Aw - d_j}^2}\,\mathbf{1}[\norm{w} \le b]\,dw
  = e^{-\frac{\beta}{2}e_{\mathrm{free},j}} \int_{\norm{v} \le b} e^{-\frac{\beta}{2}\norm{Sv - \xi_j}^2}\,dv.
  \label{eq:evidence}
\end{equation}
Pulling out the untruncated Gaussian normaliser $(2\pi/\beta)^{\tau m / 2}(\det S)^{-1}$ yields
\begin{gather}
  \log E_j(\beta) = -\tfrac{\beta}{2}e_{\mathrm{free},j} + \log B_j(\beta) + \tfrac{\tau m}{2}\log\tfrac{2\pi}{\beta} - \log\det S, \label{eq:log-evidence} \\
  B_j(\beta) = \Pr_{v \sim \mathcal N(v_{\mathrm{unc},j},\, \beta^{-1}S^{-2})}\big[\norm{v} \le b\big], \nonumber
\end{gather}
with $v_{\mathrm{unc},j} = S^{-1}\xi_j$. If $A$ is rank-deficient ($r_A < \tau m$), integrating out the $\nu_0 = \tau m - r_A$ null directions adds a factor proportional to $(b^2 - \norm{v}^2)^{\nu_0/2}$ inside the reduced integral, modifying \eqref{eq:log-evidence} at finite $\beta$ while leaving the zero-temperature limit below unchanged.

\paragraph{Zero-temperature limit.}
Let $f_j(w) = \norm{Aw - d_j}^2$ and $e_j = \min_{w \in \mathcal W_b} f_j(w)$. By continuity of $f_j$ on the compact ball $\mathcal W_b$, for any $\varepsilon > 0$ the set $\{f_j \le e_j + \varepsilon\} \cap \mathcal W_b$ has positive volume. Sandwiching the integral in \eqref{eq:evidence} between this sublevel set and $\mathcal W_b$ (valid for both full-rank and rank-deficient $A$) shows that as $\beta \to \infty$, $p_\beta(w \mid j)$ concentrates on $\argmin_{w \in \mathcal W_b} f_j(w)$ and
\begin{equation}
  -\tfrac{2}{\beta}\log E_j(\beta) \;\longrightarrow\; e_{\mathrm{free},j} + \min_{\norm{v} \le b}\norm{Sv - \xi_j}^2 = \min_{\norm{w} \le b}\norm{Aw - d_j}^2 = e_j.
  \label{eq:zero-temp}
\end{equation}
From trust-region stationarity $S(Sv - \xi_j) + \lambda v = 0$ with $\lambda \ge 0$~\cite{more1983trust}, the minimum-norm minimiser $w = \Psi v(\lambda)$ satisfies
\begin{equation}
  v_i(\lambda) = \frac{\sigma_i \xi_{j,i}}{\sigma_i^2 + \lambda}, \qquad
  \lambda = 0 \;\text{ if } \norm{S^{-1}\xi_j} \le b, \;\text{ else } \sum_{i=1}^{r_A} \frac{\sigma_i^2 \xi_{j,i}^2}{(\sigma_i^2 + \lambda)^2} = b^2,
  \label{eq:secular}
\end{equation}
whose secular equation has a unique positive root by strict monotonicity in $\lambda$. Substituting $Sv(\lambda) - \xi_j$ gives the residual split of \cref{sec:reach}:
\begin{equation}
  e_j = e_{\mathrm{free},j} + e_{\mathrm{red},j}, \qquad e_{\mathrm{red},j} = \sum_{i=1}^{r_A} \frac{\lambda^2 \xi_{j,i}^2}{(\sigma_i^2 + \lambda)^2} \ge 0,
  \label{eq:e-split}
\end{equation}
with $e_{\mathrm{red},j} = 0$ if and only if $\norm{w_{\mathrm{unc},j}} \le b$. Once the budget binds, directions with smaller singular values $\sigma_i$ are shrunk more strongly and dominate $e_{\mathrm{red},j}$.

\subsection{Motivating score for the conceptual progress rule and hysteresis}
\label{app:rules}

Minimising total residual $e_j$ over stretches can favour short lookaheads whenever $\efree$ grows faster than $\ered$ decreases. To motivate the conceptual rules \eqref{eq:frontier}--\eqref{eq:select} over a finite grid $(j, a) \in \{1, \dots, K\} \times \mathcal A_j$ (with span $\Delta a = \max a - \min a$), define a score that ignores excess residuals below $\kappa_c \ge 0$ and $\chi^2_{r_A}(p_\chi) \ge 0$:
\begin{equation}
  L_j(a) = \exp\!\Big(-\tfrac{1}{2}\big(c_j - \min_k c_k - \kappa_c\big)_+\Big)\,
           \exp\!\Big(-\tfrac{1}{2}\big(e_{\mathrm{red},j}(a) - \min_{a' \in \mathcal A_j} e_{\mathrm{red},j}(a') - \chi^2_{r_A}(p_\chi)\big)_+\Big),
  \label{eq:flat-likelihood}
\end{equation}
where $(x)_+ = \max(x, 0)$ and $c_j$ is the free residual of holding at current progress on path $j$. (This is a data-dependent score rather than a marginal of \eqref{eq:joint}.) Combining $L_j(a)^\beta$ with a progress preference $e^{\gamma_\beta a}$ recovers \eqref{eq:frontier}--\eqref{eq:select} in the limit.

\begin{proposition}\label{prop:rules}
Let $P_\beta(j, a) \propto \pi_j\, L_j(a)^\beta\, e^{\gamma_\beta a}$ over a finite candidate set with $\pi_j > 0$, $\gamma_\beta \to \infty$, and $\gamma_\beta / \beta \to 0$. As $\beta \to \infty$, $P_\beta$ concentrates on the admissible pairs with maximal $a$, recovering \eqref{eq:frontier}--\eqref{eq:select} up to ties in $a$.
\end{proposition}

\begin{proof}
Call $(j, a)$ admissible if both positive parts in \eqref{eq:flat-likelihood} vanish: $c_j \le \min_k c_k + \kappa_c$ and $e_{\mathrm{red},j}(a) \le \min_{a' \in \mathcal A_j} e_{\mathrm{red},j}(a') + \chi^2_{r_A}(p_\chi)$. Picking any $j_0 \in \argmin_k c_k$ and $a_0 \in \argmin_{a' \in \mathcal A_{j_0}} e_{\mathrm{red},j_0}(a')$ shows the admissible set is non-empty, and every admissible pair has $L_j(a) = 1$. Since the grid is finite, every inadmissible pair has total excess at least some $\epsilon_{\mathrm{gap}} > 0$, so its weight relative to an admissible pair is at most $(\max_k \pi_k / \min_k \pi_k)\exp(-\beta\epsilon_{\mathrm{gap}}/2 + \gamma_\beta \Delta a) \to 0$ as $\beta \to \infty$ with $\gamma_\beta / \beta \to 0$. On the admissible set, weights scale as $\pi_j e^{\gamma_\beta a}$, concentrating on maximal $a$ as $\gamma_\beta \to \infty$. Maximising $a$ per consistent route gives $a^*_j$ in \eqref{eq:frontier}, and maximising over consistent routes yields \eqref{eq:select}.
\end{proof}

\Cref{prop:rules} analyses the conceptual progress rule \eqref{eq:frontier}--\eqref{eq:select}, not the shared-grid envelope selector evaluated in experiments (\cref{app:frontier}).

\subsubsection{Persistence and hysteresis}
\label{app:switch-limit}

To reduce chattering between near-equal routes in the conceptual rule, a persistence filter with hard previous choice ($P_{t-1}$ one-hot on $j^*_{t-1}$) refreshes the route with probability $p_{\mathrm{sw}} \in (0, 1]$:
\begin{equation}
  P_t(j) \;\propto\; \pi_t(j)\,\big[(1 - p_{\mathrm{sw}})\,P_{t-1}(j) + p_{\mathrm{sw}}/K\big],
  \label{eq:persistence}
\end{equation}
where $\pi_t(j)$ is the pre-persistence route weight. The bracket favours the incumbent by the odds ratio $K/p_{\mathrm{sw}} - K + 1$. Choosing $p_{\mathrm{sw}} = K / (e^{\gamma_\beta h} + K - 1)$ sets this factor to $e^{\gamma_\beta h}$, equivalent to giving the incumbent a progress bonus $h$ in \cref{prop:rules}. In the limit, an admissible incumbent stays active unless another admissible route exceeds its reach by more than $h$, whereas an inadmissible incumbent still switches. In the evaluated envelope selector (\cref{app:frontier}), hysteresis is applied directly as a total-cost margin $2\kappa_c$.

\subsection{Noise levels, tolerances, and local properties of the reach test}
\label{app:tolerances}

Suppose a stretch $(j, a)$ is locally consistent with the dynamics up to its sample spread: $\mu^{(j)}(a) - \bar Z = M w^\circ + \varepsilon$ with $\varepsilon \sim \mathcal N(0, Q_j(a)^{-1})$. Conditional on fixed $Q_j(a)$ and projector $\Phi\Phi^\T$, the whitened gap is $d_j(a) = A w^\circ + \epsilon$ with $\epsilon \sim \mathcal N(0, I_{\tau n})$.
\begin{itemize}
  \item \emph{Reach tolerance.} In the reachable subspace, $\norm{\Phi^\T \epsilon}^2 \sim \chi^2_{r_A}$. If $\norm{w^\circ} \le b$, then $\ered \le \norm{\Phi^\T \epsilon}^2$ (\cref{prop:calibrated}), motivating the threshold $\chi^2_{r_A}(p_\chi)$ (with $p_\chi = 0.99$, computed via the Wilson--Hilferty approximation using the numerical rank $r_A$ of $M$ at relative threshold $10^{-9}$).
  \item \emph{Consistency scale.} In the unreachable complement of dimension $\nu_{\mathrm{dof}} = \tau n - r_A$, $\norm{(I - \Phi\Phi^\T)\epsilon}^2 \sim \chi^2_{\nu_{\mathrm{dof}}}$ with variance $2\nu_{\mathrm{dof}}$. Under independent noise across two consistent routes, the difference of their free residuals has standard deviation $2\sqrt{\nu_{\mathrm{dof}}}$, motivating $\kappa_c = 2 z_{p_\chi}\sqrt{\nu_{\mathrm{dof}}}$ ($z_{0.99} \approx 2.326$).
\end{itemize}
These thresholds serve as heuristic scales rather than formal hypothesis tests, since candidates share estimated spreads and block-diagonal precisions. Note also that rescaling $Q$ uniformly by a positive constant leaves the pure trust-region step unchanged at a fixed target while rescaling residuals against fixed $\chi^2$ quantiles.

\subsubsection{Local properties of the reach test}
\label{app:frontier-props}

Fix a candidate stretch with exact local linearisation $Z(\bar U + w) = \bar Z + Mw$ and full column rank $A = \Phi S \Psi^\T$, and let $w_{\mathrm{unc}} = A^+ d = \Psi S^{-1}\xi$ be the unconstrained step.

\begin{proposition}\label{prop:sandwich}
For every candidate stretch with $A = A(a)$ of full column rank,
\begin{equation}
  \sigma_{\min}^2 \big(\norm{w_{\mathrm{unc}}} - b\big)_+^2 \;\le\; \ered \;\le\; \sigma_{\max}^2 \big(\norm{w_{\mathrm{unc}}} - b\big)_+^2,
  \label{eq:sandwich}
\end{equation}
where $\sigma_{\min}$ and $\sigma_{\max}$ are the smallest and largest singular values of $A$. In particular, $\ered = 0$ if and only if $\norm{w_{\mathrm{unc}}} \le b$.
\end{proposition}

\begin{proof}
By \eqref{eq:split}, $\ered = \min_{\norm{v} \le b} \norm{S(v - v_f)}^2$ with $v_f = S^{-1}\xi$ and $\norm{v_f} = \norm{w_{\mathrm{unc}}}$. For any feasible $v$ ($\norm{v} \le b$), $\norm{S(v - v_f)} \ge \sigma_{\min}\norm{v - v_f} \ge \sigma_{\min}(\norm{v_f} - b)_+$, giving the lower bound upon squaring. Choosing the radial projection $v = v_f \min(1, b/\norm{v_f})$ (or $v = 0$ if $v_f = 0$) achieves $\norm{v - v_f} = (\norm{v_f} - b)_+$, yielding the upper bound.
\end{proof}

\begin{corollary}\label{cor:overshoot}
The stretch $a^*$ chosen by \eqref{eq:frontier} satisfies
\begin{equation*}
  \norm{w_{\mathrm{unc}}(a^*)} \;\le\; b + \sigma_{\min}\big(A(a^*)\big)^{-1}\Big(\min_{a'} \ered(a') + \chi^2_{r_A}(p_\chi)\Big)^{1/2}.
\end{equation*}
\end{corollary}

\begin{proof}
Combine the lower bound of \cref{prop:sandwich} at $a^*$ with the acceptance condition $\ered(a^*) \le \min_{a'} \ered(a') + \chi^2_{r_A}(p_\chi)$ in \eqref{eq:frontier}.
\end{proof}

\Cref{cor:overshoot} bounds how far the chosen target's unconstrained step can exceed $b$; the bound loosens when $\sigma_{\min}$ is small or $\min_{a'}\ered(a')$ is large, and does not certify nonlinear or actuator-box feasibility.

\begin{proposition}\label{prop:calibrated}
Fix a path, candidate grid, and prespecified candidate $a'$. If $d(a') = A w^\circ + \epsilon$ with $\norm{w^\circ} \le b$ and $\epsilon \sim \mathcal N(0, I_{\tau n})$ independent of $\Phi\Phi^\T$, then $\ered(a') \le \norm{\Phi^\T \epsilon}^2 \sim \chi^2_{r_A}$, and under the exact quantile $\chi^2_{r_A}(p_\chi)$ the reach test \eqref{eq:frontier} satisfies $\Pr(a^* \ge a') \ge p_\chi$.
\end{proposition}

\begin{proof}
Since $\norm{w^\circ} \le b$ is feasible, $e(a') \le \norm{Aw^\circ - d(a')}^2 = \norm{\epsilon}^2$. Because $(I - \Phi\Phi^\T)A = 0$, $\efree(a') = \norm{(I - \Phi\Phi^\T)\epsilon}^2$, so $\ered(a') = e(a') - \efree(a') \le \norm{\Phi^\T\epsilon}^2 \sim \chi^2_{r_A}$. Since $\min_{a''} \ered(a'') \ge 0$, the event $\norm{\Phi^\T\epsilon}^2 \le \chi^2_{r_A}(p_\chi)$ (probability $p_\chi$) implies that $a'$ passes \eqref{eq:frontier}, whence $a^* \ge a'$.
\end{proof}

\Cref{prop:calibrated} is a pointwise bound for a prespecified candidate under the conditional Gaussian assumption; it sets the scale of the reach test rather than guaranteeing freedom from false acceptance or closed-loop completion.

\newpage
\section*{ICWM Paper Checklist}

\begin{enumerate}

\item {\bf Claims}
    \item[] Question: Do the main claims made in the abstract and introduction accurately reflect the paper's contributions and scope?
    \item[] Answer: \answerYes{}
    \item[] Justification: The abstract and \cref{sec:intro} state the decoupled inference-time recoupling method (\cref{sec:method}), local theoretical analysis (\cref{app:theory}), and empirical evaluation across four simulated control environments and a simulated DROID 3D tabletop suite (\cref{sec:experiments,app:results}), matching the scope and limitations discussed in \cref{sec:conclusion}.

\item {\bf Limitations}
    \item[] Question: Does the paper discuss the limitations of the work performed by the authors?
    \item[] Answer: \answerYes{}
    \item[] Justification: \Cref{sec:conclusion} states the method's core limitations: reliance on a locally linearisable, near-deterministic world model with meaningful latent distances, slowly varying model-error drift, per-environment precision floor and covariance rank, and evaluation in simulation (including simulated DROID tabletop scenes).

\item {\bf Theory assumptions and proofs}
    \item[] Question: For each theoretical result, does the paper provide the full set of assumptions and a complete (and correct) proof?
    \item[] Answer: \answerYes{}
    \item[] Justification: Each proposition and corollary in \cref{app:theory} (\cref{app:gibbs,app:window,app:search,app:route,app:rules,app:tolerances}) states its explicit assumptions (differentiable deterministic dynamics, local linearisation, rank and conditional Gaussian residual assumptions) together with complete proofs and scope remarks.

\item {\bf Experimental result reproducibility}
    \item[] Question: Does the paper fully disclose all the information needed to reproduce the main experimental results of the paper to the extent that it affects the main claims and/or conclusions of the paper (regardless of whether the code and data are provided or not)?
    \item[] Answer: \answerYes{}
    \item[] Justification: \Cref{sec:experiments}, \cref{app:protocol}, and \cref{app:implementation} specify all environments, datasets, splits, world-model and baseline configurations (\cref{tab:env-specs,tab:baselines,tab:experiments,tab:controller-settings}), path-prior architecture and training (\cref{tab:planner}), and the complete closed-loop algorithm (\cref{alg:loop}).
    \item[] Guidelines:
    \begin{itemize}
        \item The answer NA means that the paper does not include experiments.
        \item If the paper includes experiments, a No answer to this question will not be perceived well by the reviewers: Making the paper reproducible is important, regardless of whether the code and data are provided or not.
        \item If the contribution is a dataset and/or model, the authors should describe the steps taken to make their results reproducible or verifiable.
        \item Depending on the contribution, reproducibility can be accomplished in various ways. For example, if the contribution is a novel architecture, describing the architecture fully might suffice, or if the contribution is a specific model and empirical evaluation, it may be necessary to either make it possible for others to replicate the model with the same dataset, or provide access to the model. In general. releasing code and data is often one good way to accomplish this, but reproducibility can also be provided via detailed instructions for how to replicate the results, access to a hosted model (e.g., in the case of a large language model), releasing of a model checkpoint, or other means that are appropriate to the research performed.
        \item While ICWM does not require releasing code, the conference does require all submissions to provide some reasonable avenue for reproducibility, which may depend on the nature of the contribution. For example
        \begin{enumerate}
            \item If the contribution is primarily a new algorithm, the paper should make it clear how to reproduce that algorithm.
            \item If the contribution is primarily a new model architecture, the paper should describe the architecture clearly and fully.
            \item If the contribution is a new model (e.g., a large language model), then there should either be a way to access this model for reproducing the results or a way to reproduce the model (e.g., with an open-source dataset or instructions for how to construct the dataset).
            \item We recognize that reproducibility may be tricky in some cases, in which case authors are welcome to describe the particular way they provide for reproducibility. In the case of closed-source models, it may be that access to the model is limited in some way (e.g., to registered users), but it should be possible for other researchers to have some path to reproducing or verifying the results.
        \end{enumerate}
    \end{itemize}

\item {\bf Open access to data and code}
    \item[] Question: Does the paper provide open access to the data and code, with sufficient instructions to faithfully reproduce the main experimental results, as described in supplemental material?
    \item[] Answer: \answerNo{}
    \item[] Justification: Code and scripts to reproduce path-prior training, the controller, and baselines will be released publicly upon acceptance. Underlying benchmark environments, offline datasets, and pretrained base models (LeWM, H-JEPA, V-JEPA 2-AC, and $\pi_{0.5}$) are publicly available; our custom TwoRoom $\Sigma$-LeWM and scene-adapted DROID LeWM checkpoints are described in \cref{app:droid,app:protocol}.
    \item[] Guidelines:
    \begin{itemize}
        \item The answer NA means that paper does not include experiments requiring code.
        \item Please see the ICWM code and data submission guidelines (as published by the ICWM organizers) for more details.
        \item While we encourage the release of code and data, we understand that this might not be possible, so ``No'' is an acceptable answer. Papers cannot be rejected simply for not including code, unless this is central to the contribution (e.g., for a new open-source benchmark).
        \item The instructions should contain the exact command and environment needed to run to reproduce the results. See the ICWM code and data submission guidelines for more details.
        \item The authors should provide instructions on data access and preparation, including how to access the raw data, preprocessed data, intermediate data, and generated data, etc.
        \item The authors should provide scripts to reproduce all experimental results for the new proposed method and baselines. If only a subset of experiments are reproducible, they should state which ones are omitted from the script and why.
        \item At submission time, to preserve anonymity, the authors should release anonymized versions (if applicable).
        \item Providing as much information as possible in supplemental material (appended to the paper) is recommended, but including URLs to data and code is permitted.
    \end{itemize}

\item {\bf Experimental setting/details}
    \item[] Question: Does the paper specify all the training and test details (e.g., data splits, hyperparameters, how they were chosen, type of optimizer, etc.) necessary to understand the results?
    \item[] Answer: \answerYes{}
    \item[] Justification: \Cref{sec:experiments} and \cref{app:protocol,app:implementation} specify the development and held-out task splits (including PushT parent-episode details in \cref{app:env-protocol}), training steps, optimisers, world-model checkpoints, controller hyperparameters (\cref{tab:controller-settings,tab:planner}), and ablation definitions (\cref{tab:experiments}).

\item {\bf Experiment statistical significance}
    \item[] Question: Does the paper report error bars suitably and correctly defined or other appropriate information about the statistical significance of the experiments?
    \item[] Answer: \answerYes{}
    \item[] Justification: Main four-environment tables and curves report the mean and sample standard deviation across three held-out evaluation seeds (50 episodes per seed, 150 per environment), while \cref{tab:where-to-go,tab:rank-isotropic} report the three development seeds (\cref{sec:experiments}, \cref{app:results,app:env-protocol}); DROID results report exact success counts across 12 held-out layouts per task (60 total, \cref{tab:droid}).
    \item[] Guidelines:
    \begin{itemize}
        \item The answer NA means that the paper does not include experiments.
        \item The authors should answer "Yes" if the results are accompanied by error bars, confidence intervals, or statistical significance tests, at least for the experiments that support the main claims of the paper.
        \item The factors of variability that the error bars are capturing should be clearly stated (for example, train/test split, initialization, random drawing of some parameter, or overall run with given experimental conditions).
        \item The method for calculating the error bars should be explained (closed form formula, call to a library function, bootstrap, etc.)
        \item The assumptions made should be given (e.g., Normally distributed errors).
        \item It should be clear whether the error bar is the standard deviation or the standard error of the mean.
        \item It is OK to report 1-sigma error bars, but one should state it. The authors should preferably report a 2-sigma error bar than state that they have a 96\% CI, if the hypothesis of Normality of errors is not verified.
        \item For asymmetric distributions, the authors should be careful not to show in tables or plots symmetric error bars that would yield results that are out of range (e.g. negative error rates).
        \item If error bars are reported in tables or plots, The authors should explain in the text how they were calculated and reference the corresponding figures or tables in the text.
    \end{itemize}

\item {\bf Experiments compute resources}
    \item[] Question: For each experiment, does the paper provide sufficient information on the computer resources (type of compute workers, memory, time of execution) needed to reproduce the experiments?
    \item[] Answer: \answerYes{}
    \item[] Justification: \Cref{app:timing-protocol} reports GPU hardware (NVIDIA A40 for latency profiling and Tesla V100-32GB for path-prior training), per-step latencies, redraw FLOPs ($\approx 12.5$\,TFLOP), and per-environment path-prior training time ($\approx 8.7$\,h on one V100-32GB); development and ablation sweeps across the project used additional compute beyond the final reported runs.

\item {\bf Code of ethics}
    \item[] Question: Does the research conducted in the paper conform, in every respect, with the ICWM Code of Ethics (as published by the ICWM organizers)?
    \item[] Answer: \answerYes{}
    \item[] Justification: The work uses only public simulated control benchmarks and open robotic simulation datasets and adheres to standard ethical research practices and the ICWM Code of Ethics.
    \item[] Guidelines:
    \begin{itemize}
        \item The answer NA means that the authors have not reviewed the ICWM Code of Ethics.
        \item If the authors answer No, they should explain the special circumstances that require a deviation from the Code of Ethics.
        \item The authors should make sure to preserve anonymity (e.g., if there is a special consideration due to laws or regulations in their jurisdiction).
    \end{itemize}

\item {\bf Broader impacts}
    \item[] Question: Does the paper discuss both potential positive societal impacts and negative societal impacts of the work performed?
    \item[] Answer: \answerNA{}
    \item[] Justification: This is foundational work on inference-time planning and control with learned world models evaluated exclusively in simulation, with no direct deployment or specific societal impact beyond general-purpose robotic control research.

\item {\bf Safeguards}
    \item[] Question: Does the paper describe safeguards that have been put in place for responsible release of data or models that have a high risk for misuse (e.g., pretrained language models, image generators, or scraped datasets)?
    \item[] Answer: \answerNA{}
    \item[] Justification: No high-risk or dual-use models or scraped datasets are released.

\item {\bf Licenses for existing assets}
    \item[] Question: Are the creators or original owners of assets (e.g., code, data, models), used in the paper, properly credited and are the license and terms of use explicitly mentioned and properly respected?
    \item[] Answer: \answerYes{}
    \item[] Justification: Existing benchmarks, datasets, and pretrained models (LeWM, $\Sigma$-LeWM, H-JEPA, V-JEPA 2-AC, $\pi_{0.5}$, DROID, and the underlying MuJoCo, PyMunk, DMControl, and OGBench simulation environments) are cited in \cref{sec:experiments,app:protocol} and used in accordance with their respective open-source academic licenses (such as MIT and Apache-2.0).

\item {\bf New assets}
    \item[] Question: Are new assets introduced in the paper well documented and is the documentation provided alongside the assets?
    \item[] Answer: \answerNA{}
    \item[] Justification: No new datasets or model assets are released with this submission; code will be released with documentation and license upon acceptance.

\item {\bf Crowdsourcing and research with human subjects}
    \item[] Question: For crowdsourcing experiments and research with human subjects, does the paper include the full text of instructions given to participants and screenshots, if applicable, as well as details about compensation (if any)?
    \item[] Answer: \answerNA{}
    \item[] Justification: This work does not involve crowdsourcing or research with human subjects.
    \item[] Guidelines:
    \begin{itemize}
        \item The answer NA means that the paper does not involve crowdsourcing nor research with human subjects.
        \item Including this information in the supplemental material is fine, but if the main contribution of the paper involves human subjects, then as much detail as possible should be included in the main paper.
        \item According to the ICWM Code of Ethics, workers involved in data collection, curation, or other labor should be paid at least the minimum wage in the country of the data collector.
    \end{itemize}

\item {\bf Institutional review board (IRB) approvals or equivalent for research with human subjects}
    \item[] Question: Does the paper describe potential risks incurred by study participants, whether such risks were disclosed to the subjects, and whether Institutional Review Board (IRB) approvals (or an equivalent approval/review based on the requirements of your country or institution) were obtained?
    \item[] Answer: \answerNA{}
    \item[] Justification: This work does not involve human subjects or IRB-regulated data.
    \item[] Guidelines:
    \begin{itemize}
        \item The answer NA means that the paper does not involve crowdsourcing nor research with human subjects.
        \item Depending on the country in which research is conducted, IRB approval (or equivalent) may be required for any human subjects research. If you obtained IRB approval, you should clearly state this in the paper.
        \item We recognize that the procedures for this may vary significantly between institutions and locations, and we expect authors to adhere to the ICWM Code of Ethics and the guidelines for their institution.
        \item For initial submissions, do not include any information that would break anonymity (if applicable), such as the institution conducting the review.
    \end{itemize}

\item {\bf Declaration of LLM usage}
    \item[] Question: Does the paper describe the usage of LLMs if it is an important, original, or non-standard component of the core methods in this research? Note that if the LLM is used only for writing, editing, or formatting purposes and does not impact the core methodology, scientific rigorousness, or originality of the research, declaration is not required.
    \item[] Answer: \answerNA{}
    \item[] Justification: Large language models are not part of the proposed planning, world-modeling, or control methodology.
    \item[] Guidelines:
    \begin{itemize}
        \item The answer NA means that the core method development in this research does not involve LLMs as any important, original, or non-standard components.
        \item Please refer to the ICWM LLM policy (as published by the ICWM organizers) for what should or should not be described.
    \end{itemize}

\end{enumerate}

\end{document}